\documentclass[10pt,twocolumn,letterpaper]{article}

\usepackage[pagenumbers]{cvpr} 

\usepackage{cuted} 

\usepackage{currfile} 

\usepackage{caption} 

\newcommand{\method}{Robot Design-and-Use Agent}
\newcommand{\benchmark}{RDUA-Bench}
\newcommand{\vpara}[1]{\noindent\textbf{#1}}

\usepackage{booktabs}
\usepackage{longtable}
\usepackage{amssymb}
\usepackage{xcolor}
\usepackage{makecell}
\usepackage{multirow}
\usepackage{tabularx}
\usepackage{array}
\usepackage{listings}

\usepackage{pifont}
\usepackage{graphicx}

\newcommand{\cmark}{\textcolor{green!60!black}{\ding{51}}}
\newcommand{\xmark}{\textcolor{red}{\ding{55}}}
\newcommand{\pmark}{\textcolor{orange!85!black}{\ensuremath{\triangle}}}
\newcolumntype{C}{>{\centering\arraybackslash}X}
\makeatletter
\newcommand{\blfootnote}[1]{%
  \begingroup
  \def\@thefnmark{}%
  \renewcommand{\@makefntext}[1]{\noindent\raggedright##1}%
  \@footnotetext{#1}%
  \endgroup
}
\makeatother

\definecolor{cvprblue}{rgb}{0.21,0.49,0.74}
\usepackage[pagebackref,breaklinks,colorlinks,allcolors=cvprblue]{hyperref}

\def\confName{CVPR}
\def\confYear{2027}

\title{Robot Design-and-Use Agent: Towards Autonomous Embodied Morphology-Control Co-Design for Modular Manipulators}

\author{
Alfonsus Rodriques Rendy$^{1}$ \qquad
Jiacheng Liu$^{2}$ \qquad
Zeyu Xiao$^{3}$ \qquad 
Hao Wen$^{1}$ \\
Ya-Qin Zhang$^{1}$ \qquad 
Yuanchun Li$^{1*}$\\
$^{1}$ Institute for AI Industry Research (AIR), Tsinghua University \\
$^{2}$ Peking University
$^{3}$ University of the Chinese Academy of Sciences 
}

\begin{document}
\maketitle
\blfootnote{* Corresponding Author: Yuanchun Li (liyuanchun@air.tsinghua.edu.cn)}
\begin{strip}
    \centering
    \includegraphics[width=1\linewidth]{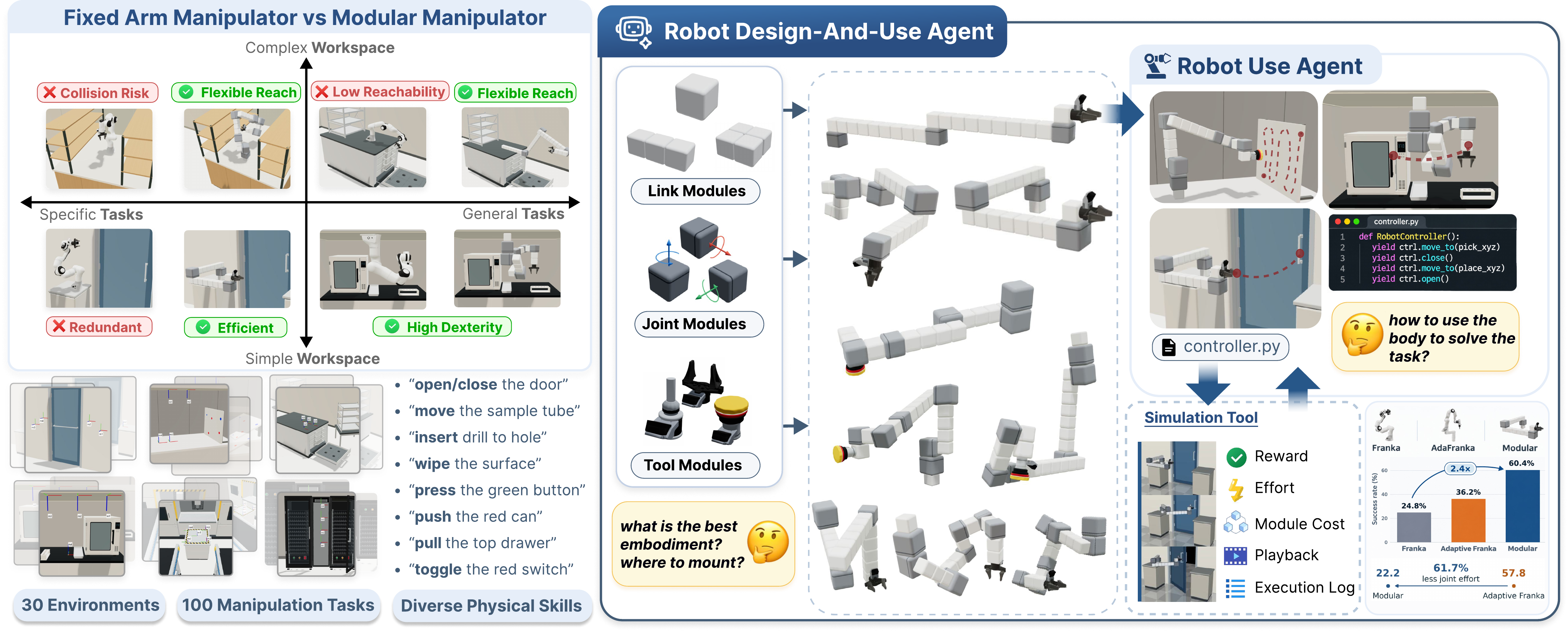}
    \label{fig:overview}
    \captionsetup{hypcap=false}
    \captionof{figure}{Unlike fixed arms that are often mismatched to task demands, modular manipulators adapt their structure to each scenario. Accordingly, we extend Robot Use Agents (RUAs) into Robot Design-and-Use Agents (RDUAs), which optimize robot morphology and mounting before generating a controller.}
    \captionsetup{hypcap=true}
    \label{fig:overview}
\end{strip}

\begin{abstract}
Modular robots enable task-specific morphological adaptation, but exploiting this flexibility requires jointly optimizing module configurations and control policies over a combinatorial design space. Effective co-design demands spatial and physical reasoning over configuration-dependent kinematics and dynamics, including workspace reachability, collision avoidance, and motion feasibility. While recent multimodal agents have improved spatial and physical reasoning capabilities and enabled Robot-Use Agents (RUAs), whether these capabilities extend to morphology–control co-design remains largely unexplored. We introduce Robot Design-and-Use Agents (RDUAs), extending RUAs from operating static hardware to jointly designing morphologies and synthesizing task-specific control policies. We also present \benchmark, a benchmark of 100 manipulation tasks across 30 environments evaluating task success, torque effort, and module cost under physical feasibility constraints. Our experiments demonstrate that simulation-in-the-loop multimodal agents can self-explore to discover task-optimized morphologies and executable policies, achieving higher success rates and lower torque effort than fixed-embodiment baselines. Project page: \url{https://rdu-agent.github.io}
\end{abstract}

\section{Introduction}
\label{sec:intro}

Embodied intelligence is shaped not only by how an agent perceives and acts, but also by the physical \emph{embodiment} through which it interacts with the world \cite{wang2025embodiedcodesignrapidlyevolving}. 
A manipulator's embodiment determines its reachable workspace and kinematic dexterity, directly constraining which tasks it can perform in a given environment.
However, task requirements and workspace geometries vary substantially, making a fixed morphology an inevitable compromise: a highly capable 6-axis arm may be over-provisioned for simple tasks, yet remain unsuitable for geometrically constrained workspaces due to insufficient reach or collision risks  (Figure \ref{fig:overview}). 
Modular manipulators offer an alternative by enabling their link–joint structures and mounting to be reconfigured according to task and environmental requirements, balancing physical capability with structural complexity and resource efficiency \cite{Chen2016}. 
Realizing this adaptability requires spatial and physical reasoning over 3D workspace geometry to identify feasible mounting configurations, assess reachability and collision constraints, and jointly determine \emph{what} body to build and \emph{how} to control it.

Recent advances in multimodal foundation models have demonstrated strong capabilities in physical reasoning, giving rise to Robot-Use Agents (RUAs) \cite{chen2026volo, pmlr-v306-fu26u, lu2026aspireagenticskillsdiscovery, isola2026robotuseagents}. However, existing RUAs operate under the assumption of a fixed embodiment, treating the robot's embodiment as immutable inputs rather than variables to be optimized. Unlocking the full potential of modular robots requires extending this paradigm from robot use to \emph{Robot Design-and-Use Agents} (RDUAs), agents that autonomously construct task-suited morphologies and synthesize corresponding control policies. This shift raises a fundamental question: \textit{given a task, its 3D workspace, and a library of available modules, can an agent jointly determine what robot body to build and how to control it to accomplish the task?}

Answering this question requires evaluating agents on both morphological synthesis and interactive manipulation, yet existing works treat these dimensions independently as shown in Table \ref{tab:benchmark_comparison}. On one hand, recent embodied manipulation works have expanded policy evaluation across diverse environments \cite{liu2023libero, pmlr-v205-li23a, Mu_2025_CVPR, robocasa365, chen2026robodojo}, but they predominantly assume fixed embodiments, focusing either on open tabletop scenes or mobile platforms rather than reconfigurable embodiments. On the other hand, existing works for morphological design focus primarily on soft-body locomotion \cite{bhatia2021evolution, wang2023softzoo} and end-effector tools \cite{gao2025vlmgineer}. While modular manipulator works \cite{mayer2024cobra, lei2025taskdrivenplannerintheloopcomputationaldesign} explore morphology optimization, they evaluate kinematic reachability and low-level trajectory tracking rather than task-level manipulation grounded in visual observations and natural-language instructions.

To enable systematic evaluation, we introduce \textbf{\benchmark}, a simulation benchmark for workspace-aware co-design of modular manipulators across 100 tasks and 30 environments. Given multimodal 3D scene descriptions, agents jointly synthesize embodiment, and control policies, evaluated on task success, actuation effort, and module cost. Building on \benchmark, we present a minimalist RDUA framework that unifies co-design into a single code-space optimization loop. By exposing domain-specific languages (DSLs), a simulation tool, and a motion planning API, RDUA enables off-the-shelf coding agents to iteratively co-evolve embodiment and control from execution diagnostics, substantially outperforming fixed-embodiment baselines in both success rate and efficiency.

In summary, our main contributions are:
\begin{itemize}
    \item \textbf{Problem Formulation:} We formalize agentic robot co-design and introduce \benchmark, a MuJoCo-based simulation benchmark spanning a wide spectrum of workspace geometries and task complexities.
    \item \textbf{System Architecture:} We build an end-to-end pipeline for simulating modular manipulators featuring a robot design abstraction, domain-specific languages (DSLs) as a unified interface, and dedicated scene compilers.
    \item \textbf{Agentic Framework:} We frame co-design as a unified coding problem and propose the RDUA system, a lightweight framework leveraging off-the-shelf coding agents that significantly outperforms fixed-embodiment baselines in both task success rate and torque efficiency.
\end{itemize}

\begin{table}[t]
\centering
\small
\setlength{\tabcolsep}{5pt}
\renewcommand{\arraystretch}{1.2}
\begin{tabular}{lcccc}
\toprule
\textbf{Benchmarks}
& \shortstack{\textbf{Platform}}
& \shortstack{\textbf{Design}}
& \shortstack{\textbf{Control}}
& \shortstack{\textbf{VisLang}} \\
\midrule
EvoGym \cite{bhatia2021evolution}  & Soft-robots  & \cmark & \cmark & \xmark \\
CoBRA \cite{mayer2024cobra}        & Modular arm  & \cmark & \xmark & \xmark \\
LIBERO \cite{liu2023libero}       & Single arm & \xmark & \cmark & \cmark \\
RoboCasa \cite{robocasa365}       & Mobile arm  & \xmark & \cmark & \cmark \\
RoboTwin \cite{Mu_2025_CVPR}       & Bimanual  & \xmark & \cmark & \cmark \\
VLMgineer \cite{gao2025vlmgineer} & Single arm  & \pmark & \cmark & \cmark \\
\midrule
\textbf{\benchmark} & Modular arm & \cmark & \cmark & \cmark \\
\bottomrule
\end{tabular}
\caption{
Comparison of manipulation benchmarks across robot platform, design and control optimization, and vision-language grounding (\cmark: supported; \pmark: tool design only; \xmark: unsupported).
}
\label{tab:benchmark_comparison}
\end{table}

\section{Related Work}
\label{sec:related}
\vpara{Embodiment and Control Co-Design.}
Inspired by biological evolution, early robot co-design deployed evolutionary search to jointly optimize morphologies and controllers \cite{sims1994evolving, lipson2000automatic}. Modern frameworks extend this paradigm with learning-based methods, co-evolving voxel-based soft robots for locomotion \cite{bhatia2021evolution, wang2023softzoo} or searching over kinematic graphs to discover rigid-body structures alongside generalizable policies \cite{zhao2020robogrammar, gupta2021metamorph}. More recently, generative approaches tokenize embodiments to condition morphology synthesis on target motions \cite{ha2026transformer} or benchmark embodiment-policy co-optimization across standardized tasks \cite{newatia2026codesigngym}. RDUA complements these works by exploring an agent-driven approach for co-design of modular manipulators.

\vpara{Task-Driven Modular Manipulator Synthesis.}
Closer to our domain, specialized methods synthesize rigid manipulators from discrete module libraries via formal kinematic verification \cite{althoff2019effortless}, joint link-and-trajectory optimization \cite{ha2018computational}, and reinforcement learning \cite{whitman2020modular}. Built on standardized simulation and benchmarking suites \cite{kulz2023timor, mayer2024cobra}, recent frameworks apply lexicographic evolutionary search to balance reachability, payload, and hardware complexity \cite{kulz2024optimizing}, extending to end-to-end construction pipelines \cite{kulz2024holistic}. Complementing morphology design, research on base placement in cluttered workspaces leverages pre-computed 3D reachability maps \cite{reister2022combining}, hierarchical constraint relaxation \cite{zhao2025bstar}, or learned inverse reachability distributions \cite{jauhri2022learning}. While emerging approaches jointly optimize discrete module composition and base placement \cite{romiti2023joint, kulz2024optimizing}, they remain limited to static reachability or open-loop trajectory metrics with limited exploration of agentic approaches. In contrast, RDUA couples discrete morphology synthesis and constrained base placement directly with task execution, jointly evaluating downstream task success and embodiment efficiency.

\vpara{Agents for Robot Design and Control.}
Closing the co-design loop requires synthesizing both a task-appropriate morphology and a controller for the resulting embodiment, yet recent foundation-model approaches largely address these problems in isolation. On the design side, LLMs and VLMs have been paired with evolutionary search to refine robot morphologies \cite{qiu2026robomorph} or co-design task-specific tools \cite{liu2023learning, gao2025vlmgineer}. On the control side, programmatic and agentic paradigms translate instructions into executable policies via composed APIs \cite{liang2023codeaspolicies, pmlr-v306-fu26u}, integrate learned visuomotor tools for long-horizon recovery \cite{chen2026volo, zhang2026harnessvla}, or establish cross-embodiment action abstractions \cite{chen2026show}. Building on these, RDUA investigates whether multimodal agents can bridge design and control—jointly reasoning over 3D workspace constraints to configure embodiment before providing the control policy.

\section{\method}
\label{sec:method}
\begin{figure*}[t]
    \centering
    \includegraphics[width=1\linewidth]{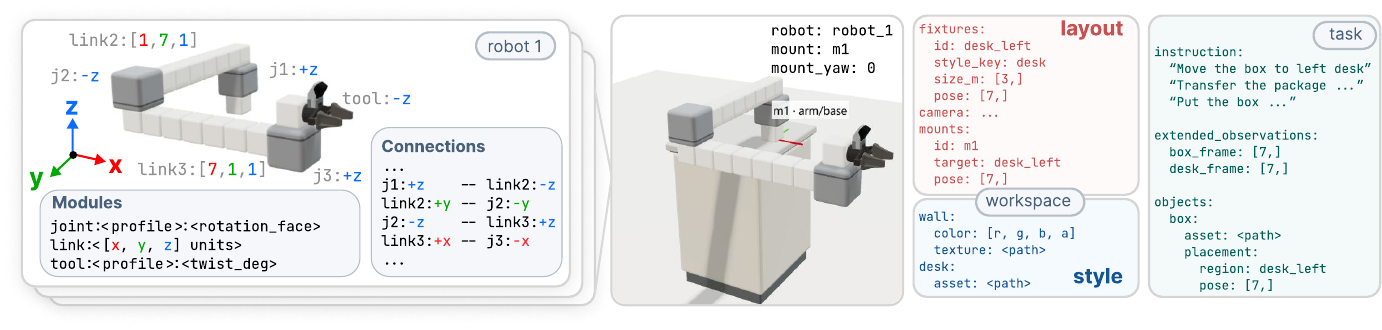}
    \caption{Overview of the DSLs used to specify task scenes. The robot DSL (left) describes  robot morphology. The mount DSL (center) specifies how a robot instance is attached to a workspace. The workspace DSL and the task DSL (right)  specify the task scenario.}
    \label{fig:dsl_illustration}
\end{figure*}

\subsection{Problem Formulation}

\vpara{Robot Manipulation as a Co-Design Problem.}
We formulate robot manipulation within an environment $\mathcal{W}$ as a co-design problem that jointly considers robot embodiment and control policy. Formally, we define an embodiment as
\begin{equation}
    \mathbf{e} = \{(r_i, m_i)\}_{i=1}^{n_e},
\end{equation}
where $n_e$ denotes the number of robots. Each pair $(r_i, m_i)$ specifies a robot morphology $r_i$ and its mounting pose $m_i \in \mathrm{SE}(3)$ which specifies the base pose within the environment.

A valid embodiment must satisfy two constraints. First, each robot structure $r_i$ must be physically feasible and constructible from the modules in the predefined module library. Second, each mounting position must lie within the mounting constraints specified by the environment $\mathcal{W}$. We denote the set of all valid embodiments by $\mathcal{E}(\mathcal{W})$.

Given a manipulation task $\mathcal{T}$, the co-design objective is to identify an embodiment $\mathbf{e}$ and a corresponding control policy $\pi$ that maximize an objective function (e.g. task performance and efficiency) while satisfying the constraints:
\begin{equation}
    \max_{\mathbf{e},\,\pi} \ J(\mathbf{e}, \pi; \mathcal{T}, \mathcal{W})
    \quad \text{s.t.} \quad
    \mathbf{e} \in \mathcal{E}(\mathcal{W}), \ \pi \in \Pi(\mathbf{e})
\end{equation}
where $J$ measures the performance of the resulting robot system on task $\mathcal{T}$, and $\Pi(\mathbf{e})$ denotes the set of control policies applicable to embodiment $\mathbf{e}$.

\vpara{Modular Manipulator Design Space.}
The morphology of a modular manipulator $r$ is represented as a rooted kinematic tree $G = (V, E)$, where $V = \{v_1, v_2, \dots, v_m\}$ denotes the set of instantiated modules and $E$ denotes the set of physical connections between them (Figure \ref{fig:dsl_illustration} left). 

All module geometries and connection interfaces are defined on a common 3D grid aligned with the robot-design coordinate axes $(x, y, z)$, where each cubic voxel has a unit length $\ell$. To formalize module interfaces, we define the discrete set of axis-aligned face orientations as $\mathcal{F} = \{\pm x, \pm y, \pm z\}$. Together, these design choices allow us to approximate arbitrary manipulator topologies while mapping interface connections cleanly onto a formal grammar.

Each module $v \in V$ belongs to one of three functional module categories:
\begin{itemize}
    \item \textbf{Link Modules ($V_{\text{link}}$):} Rigid structural elements parameterized by their discrete voxel dimensions $\mathbf{s}_v = (n_x, n_y, n_z) \in \mathbb{N}^3$ along the respective coordinate axes.
    \item \textbf{Joint Modules ($V_{\text{joint}}$):} Actuated revolute joints parameterized by a tuple $(p_v, a_v)$, where $a_v \in \mathcal{F}$ denotes the actuation axis/face and $p_v$ specifies the physical profile. This profile couples module dimensions (scaling lengths to accommodate motor housing size) with peak torque capacity, ensuring physically realistic actuator sizing.
    \item \textbf{Tool Modules ($V_{\text{tool}}$):} Terminal end-effectors parameterized by a tuple $(\kappa_v, \psi_v)$, where $\kappa_v$ identifies the tool profile and $\psi_v \in [0, 2\pi)$ defines the mounting twist angle about the mounting face. Tool modules act strictly as leaf nodes in the kinematic tree and cannot accept child attachments.
\end{itemize}

Physical attachments are represented by directed edges $e = ((u, f_u), (v, f_v)) \in E$, indicating that face $f_u \in \mathcal{F}$ of parent module $u$ is rigidly coupled to face $f_v \in \mathcal{F}$ of child module $v$. The graph is required to be connected and acyclic, with each non-root module having exactly one parent, thereby forming a rooted kinematic tree.

\vpara{Base Mounting Parameterization.}
To anchor each manipulator $r_i$ within the workspace $\mathcal{W}$, its mounting pose $m_i \in \mathrm{SE}(3)$ specifies the world-frame coordinate transformation of the robot's base interface (Figure~\ref{fig:dsl_illustration} center). Specifically, $m_i$ defines the pose of the local reference frame centered on the $-z$ face of the root base module $v_{\text{base}}$, with the $-z$ face serving as the physical attachment surface and its normal defining the attachment orientation.

\subsection{\benchmark}

Unlike existing manipulation benchmarks that evaluate control policies on fixed hardware, \benchmark{} requires agents to jointly determine both the embodiment and its executable controller. \benchmark\, comprises 10 base scenes, each instantiated with three layout variations, and 100 manipulation tasks distributed 20 task suites with three difficulty levels., testing whether an agent can reason over reachability, collision geometry, and task kinematics to co-design hardware and control policies.

\vpara{Benchmark Design Principle.}
Standard 6-axis robot arms represent a rigid morphological compromise: they are over-parameterized for simple, specialized tasks, yet struggle with collisions and reachability in constrained environments where tailored kinematics and mounting are required. To capture these trade-offs, we structure our benchmark along two axes: \emph{workspace complexity}, spanning compact, collision-free environments (e.g., open tabletops) to cluttered, narrow, or extended layouts; and \emph{task complexity}, ranging from specialized, single-trajectory tasks (e.g., opening or closing a door) to general, multi-step manipulation (e.g., opening a drawer before pick-and-place).

To cover both axes of this design space, we instantiate our benchmark across ten realistic scenes with varying workspace and task constraints. Along the \emph{workspace complexity} axis, these scenes progressively increase geometric and collision constraints, ranging from open countertops to cramped shelves with complex obstacles. Each scene also includes three layout variations that perturb fixture dimensions, distances, and spatial arrangements (with tasks fixed) to evaluate an agent's ability to adapt its embodiment. Along the \emph{task complexity} axis, three difficulty levels scale trajectory intricacy: \emph{easy} tasks isolate single atomic skills (e.g., opening/closing articulated objects, surface wiping, or drill insertion), \emph{medium} tasks combine two atomic skills or repeated actions (e.g., opening/closing followed by button pressing, or multi-object pick-and-place), and \emph{hard} tasks require long-horizon, multi-step workflows integrating multiple skills.

\vpara{Simulation and DSLs.}
\benchmark\, is built on MuJoCo~\cite{todorov2012mujoco} with a Gymnasium-compatible interface~\cite{towers2026gymnasium}. The \benchmark\, simulator supports automated robot design compilation through a suite of domain-specific languages (DSLs). Specifically, it provides: (1) a compact, structured workspace representation for both agent context and scene compiler, and (2) a modular embodiment representation coupled with an automated compilation pipeline.

The compilation pipeline operates in two stages. First, the scene compiler parses the workspace and task specifications $(\mathcal{W}, \mathcal{T})$ from the workspace and task DSLs (Figure \ref{fig:dsl_illustration} right). Here, $\mathcal{W} = (\mathcal{S}, \mathcal{C}, \mathcal{M})$ encodes the static scene fixtures $\mathcal{S}$, the camera set $\mathcal{C}$, and the admissible mounting frames $\mathcal{M} = \{m_1, \dots, m_{n_m}\} \subset \mathrm{SE}(3)$, while $\mathcal{T} = (\mathcal{O}, \Omega, l)$ specifies the manipulable objects $\mathcal{O}$, the agent's observation space $\Omega$, and the natural-language task instruction $l$. Second, the agent outputs an embodiment $\mathbf{e} = \{(r_i, m_i)\}_{i=1}^{n_e}$ encoded in the robot and mount DSLs, which the compiler validates against $\mathcal{E}(\mathcal{W})$, converts into simulation-ready robot models, and mounts at the specified poses $m_i$ within the scene.

\begin{figure*}[t]
    \centering
    \includegraphics[width=1\linewidth]{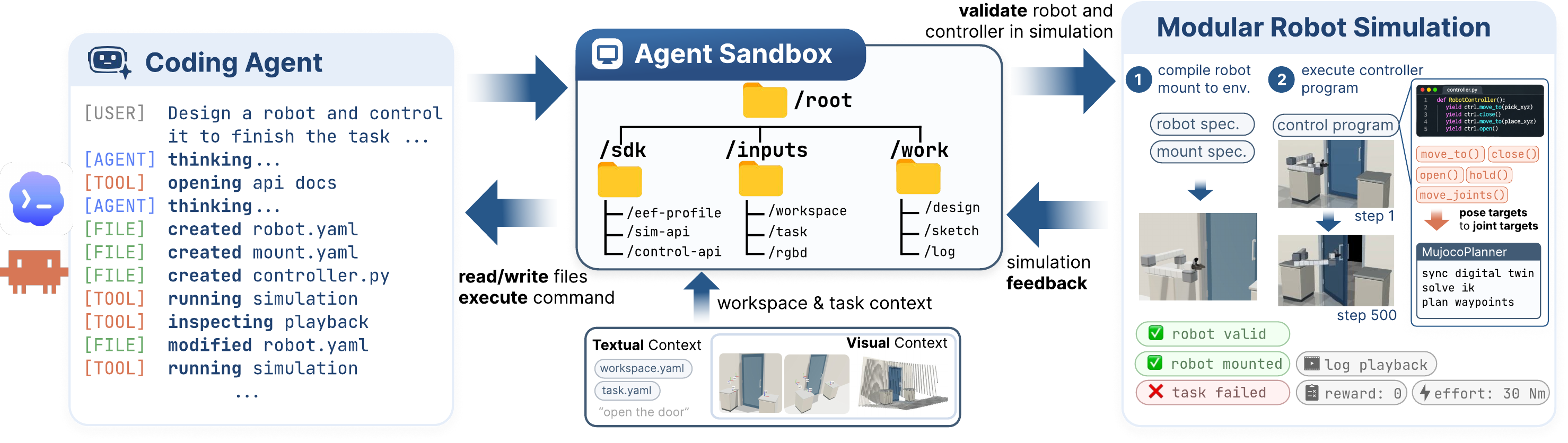}
    \caption{The architecture of the RDUA system. The RDUA system equips an off-the-shelf coding agent with multimodal representations of the environment, task descriptions, a control interface, and simulation tools. Using these resources, the agent autonomously explores the design space and co-designs a task-specific robot and its executable controller.}
    \label{fig:rdua_system}
\end{figure*}



\vpara{Evaluation Metrics.}
We evaluate each generated robot across three dimensions: task performance, execution efficiency, and hardware complexity. While task success shows whether the robot can solve the task, the two efficiency metrics penalize unnecessarily bulky hardware and high-torque movements. For each episode $i$, the metrics are defined as:

\begin{itemize}
    \item \textbf{Success Rate.} We represent task success using a binary indicator $r_{i}\in\{0,1\}$, where 1 indicates successful task.
    \item \textbf{Joint Effort.} Joint effort quantifies the controller's overall torque demand and serves as a measure of actuation effort; lower values indicate lower torque demand. Specifically, we measure the average per-step sum of absolute joint torques:
        \begin{equation}
        e_{i}
        = \frac{1}{T_{i}}
        \sum_{t=1}^{T_{i}}
        \sum_{j=1}^{J_{i}}
        |\tau_{i,j,t}|,
        \label{eq}
        \end{equation}
        where $T_{i}$ and $J_{i}$ denote the number of control steps and joints, and $\tau_{i,j,t}$ is the torque of joint $j$ at step $t$.
    \item \textbf{Module Cost.} This metric quantifies hardware complexity using a predefined cost score for each module, reflecting the relative hardware and manufacturing costs of the modules. Simpler structural components are assigned lower costs, while specialized tool modules and higher-torque joints receive higher costs to reflect their greater hardware requirements. Formally, $c_{i}=\sum_{u\in\mathcal{M}_{i}}c(u)$, where $\mathcal{M}_{i}$ is the set of modules in the embodiment and the cost assigned to module $u$ is given by $c(u) = 1$ for a link module, $4$ for a $4\,\text{Nm}$ motorized joint, $8$ for a $20\,\text{Nm}$ motorized joint, and $10$ for a tool module (i.e., $c(u) \in \{1, 4, 8, 10\}$).
\end{itemize}

\subsection{Robot Design-and-Use Agent System}
Jointly optimizing robot embodiment and control policies presents a fundamental challenge: tight coupling across heterogeneous spaces. Unlike fixed-embodiment manipulation, co-design requires reasoning simultaneously over a combinatorial design space and sequential closed-loop control. A minor change in embodiment invalidates existing control solutions and shifts the reachable workspace, forcing policies to be re-derived from scratch.

\vpara{Co-Design as Unified Code-Space Optimization.}
Recent advances demonstrate that off-the-shelf coding agents already possess strong spatial reasoning and iterative debugging capabilities, enabling them to synthesize executable manipulation controllers. We extend this capability one step further by treating embodiment design as an additional decision variable within the same coding task.

Rather than constructing complex, domain-specific multi-agent pipelines, we adopt a \emph{minimalist design} built directly on an off-the-shelf coding agent. By representing both the embodiment and its control logic as structured files in a shared workspace, RDUA unifies co-design into a single code-space optimization loop (Figure \ref{fig:rdua_system}). 

\vpara{Multimodal Perception via Standard I/O.}
To ground the agent's design and control decisions, we expose the 3D environment through standard filesystem I/O. Given a natural-language task instruction, the agent receives and actively inspects three forms of workspace and task information:
\begin{itemize}
    \item \textbf{Symbolic Specifications:} Workspace and task DSL files encoding object geometries, poses, and semantic labels.
    \item \textbf{Visual and Geometric Observations:} Multi-view RGB images, depth maps, and calibrated camera parameters (enabling 3D point-cloud reconstruction) that the agent can inspect directly or query via Python scripts.
    \item \textbf{Task Specifications:} Natural-language instructions defining the manipulation goals.
\end{itemize}

\begin{figure*}[t]
    \centering
    \includegraphics[width=1\linewidth]{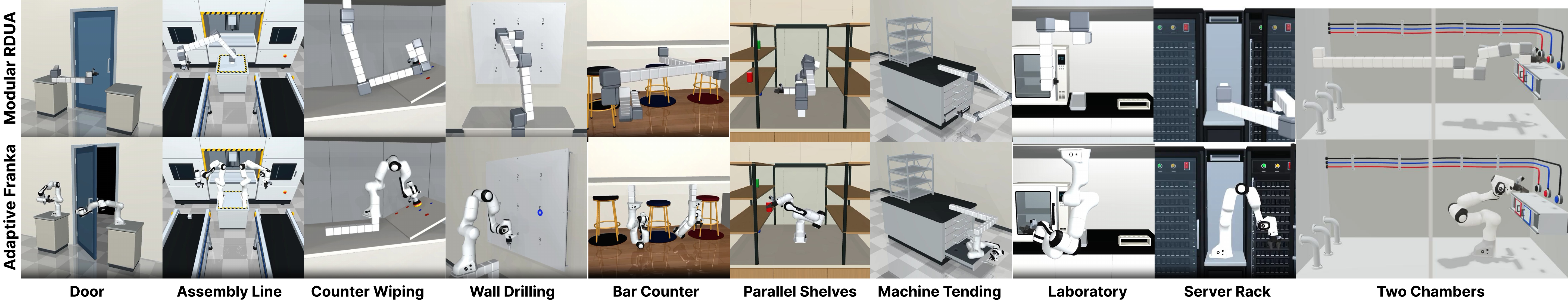}
    \caption{Example embodiments generated for each workspace in \benchmark. Modular RDUA can adapt both the morphology and its mounting, whereas Adaptive Franka retains the fixed Franka body while allowing its mounting structure to be extended using modular links.}
    \label{fig:embodiment_sample}
\end{figure*}

\vpara{Co-Design via Self-Exploration in Code Space.}
RDUA operates inside a sandboxed environment containing read-only simulation/control SDKs and a writable working directory. Within this workspace, a single agent autonomously explores and refines both the embodiment and its control program by generating three artifacts:
\begin{enumerate}
    \item \textbf{Morphology Specification}: defines the kinematic and structural topology of the robot, $r_i$.
    \item \textbf{Robot Mounting Configuration}: defines the mounting parameters of all agent-generated robots within the workspace, $(r_i, m_i)$.
    \item \textbf{Control Policy Program}: implements the task-specific manipulation policy $\pi \in \Pi(\mathbf{e})$ for each task.
\end{enumerate}
Through an iterative read--write--execute loop, the agent evaluates candidate embodiments and controllers in simulation, leveraging structured execution diagnostics (e.g., IK failures, collision logs, and execution video playback) to co-evolve embodiment and control until the tasks succeed.

\vpara{Control Abstraction via Motion Planner API.}
To keep the agent's action space compact and avoid low-level motor control overhead, the synthesized control policy is built on a two-layer control interface backed by a Motion Planner API utilizing a digital twin compiled into MuJoCo:
\begin{itemize}
    \item \textbf{High-Level Policy Layer:} The agent invokes task-agnostic primitives for end-effector pose targets and gripper actuation.
    \item \textbf{Low-Level Execution Layer:} Each primitive call is resolved via inverse kinematics and collision-aware trajectory planning against the digital twin, producing physically feasible joint-space commands at every step.
\end{itemize}
\section{Experiments}
\label{sec:experiments}


\subsection{Setup}
We evaluate RDUA on \benchmark\ tasks using Codex (powered by GPT-6.1-Sol with high reasoning effort) as the backbone coding agent. For a controlled comparison, each task suite is allocated a fixed exploration budget of one hour and at most 100 simulation trials to evaluate candidate embodiment–controller pairs, with the agent permitted to instantiate up to $n_e = 8$ embodiments into the workspace.

\vpara{Baselines.} To evaluate the necessity of joint morphology and policy co-design relative to the Robot-Use Agent (RUA) paradigm, we establish two baselines using a fixed 7-DoF Franka Panda arm. To avoid trivial reachability failures across diverse layouts, both baselines are granted spatial placement flexibility without altering arm kinematics. In \emph{Fixed-Morphology (Franka RUA)}, the agent selects from discrete mounting poses and synthesizes control policy. To separate base-positioning constraints from intrinsic kinematic limits, \emph{Modular-Base (Adaptive Franka RUA)} allows the agent to assemble static link modules to adjust the fixed arm's mounting position (see Figure~\ref{fig:embodiment_sample}).
\begin{table*}[t]
  \centering
  \caption{Main results on \benchmark. \textbf{Modular RDUA} jointly synthesizes manipulator morphology, mounting pose, and control policy, whereas \textbf{Fixed-Morphology (Franka RUA)} and \textbf{Modular-Base (Adaptive Franka RUA)} operate a fixed 7-DoF Panda arm via discrete mount selection and modular base extensions, respectively. A single Panda arm incurs a baseline module cost of 68 (four large joints, three small joints, one EEF tool, and 14 link voxel equivalents).}
  \label{tab:main-results}
  \setlength{\tabcolsep}{4pt}
  \renewcommand{\arraystretch}{1.12}
  \resizebox{\textwidth}{!}{%
    \begin{tabular}{@{}ll*{3}{rrr}@{}}
      \toprule
      \multirow{2}{*}{Level} & \multirow{2}{*}{Task suite}
        & \multicolumn{3}{c}{Modular RDUA} & \multicolumn{3}{c}{Fixed-Morphology (Franka RUA)} & \multicolumn{3}{c}{Modular-Base (Adaptive Franka RUA)} \\
      \cmidrule(lr){3-5}\cmidrule(lr){6-8}\cmidrule(lr){9-11}
        & & Success (\%) $\uparrow$ & Effort $\downarrow$ & Module cost $\downarrow$
          & Success (\%) $\uparrow$ & Effort $\downarrow$ & Module cost $\downarrow$
          & Success (\%) $\uparrow$ & Effort $\downarrow$ & Module cost $\downarrow$ \\
      \midrule
      \multirow{10}{*}{Easy} & Door E1 & \textbf{100.00} & \textbf{15.72} & \textbf{46.67} & 83.33 & 88.45 & 90.67 & 66.67 & 91.72 & 116.00 \\
       & Assembly Line E1 & \textbf{100.00} & \textbf{38.03} & \textbf{63.67} & 0.00 & \textemdash & 68.00 & 0.00 & \textemdash & 117.67 \\
       & Counter Wiping E1 & \textbf{94.44} & \textbf{33.18} & \textbf{49.67} & 55.56 & 112.40 & 113.33 & \textbf{94.44} & 64.86 & 69.33 \\
       & Wall Drilling E1 & \textbf{100.00} & \textbf{23.46} & \textbf{55.33} & 55.56 & 37.62 & 68.00 & \textbf{100.00} & 43.78 & 70.33 \\
       & Laboratory E1 & \textbf{100.00} & \textbf{1.83} & \textbf{29.00} & \textbf{100.00} & 60.80 & 68.00 & 66.67 & 61.86 & 91.33 \\
       & Machine Tending E1 & \textbf{100.00} & \textbf{41.53} & \textbf{43.67} & 26.67 & 74.82 & 68.00 & 40.00 & 55.99 & 69.33 \\
       & Server Rack E1 & \textbf{66.67} & \textbf{18.12} & \textbf{37.00} & 41.67 & 70.47 & 68.00 & 16.67 & 76.95 & 69.00 \\
       & Server Rack E2 & \textbf{73.33} & \textbf{21.93} & \textbf{55.00} & 40.00 & 59.76 & 68.00 & 20.00 & 90.77 & 90.67 \\
       & Two Chambers E1 & \textbf{100.00} & \textbf{5.10} & \textbf{44.00} & 0.00 & \textemdash & 68.00 & \textbf{100.00} & 43.83 & 68.00 \\
      \cmidrule(lr){2-11}
       & Mean & \textbf{92.72} & \textbf{22.10} & \textbf{47.11} & 44.75 & 72.05 & 75.56 & 56.05 & 66.22 & 84.63 \\
      \midrule
      \multirow{7}{*}{Medium} & Bar Counter M1 & \textbf{23.81} & \textbf{55.04} & \textbf{57.33} & 0.00 & \textemdash & 113.33 & 4.76 & 187.78 & 164.00 \\
       & Parallel Shelves M1 & \textbf{66.67} & \textbf{31.93} & \textbf{56.33} & 33.33 & 49.77 & 90.67 & 40.00 & 58.62 & 68.00 \\
       & Parallel Shelves M2 & \textbf{60.00} & \textbf{22.22} & \textbf{47.00} & 0.00 & \textemdash & 90.67 & 0.00 & \textemdash & 68.00 \\
       & Laboratory M2 & 22.22 & \textbf{29.72} & \textbf{61.00} & \textbf{33.33} & 80.75 & 113.33 & 27.78 & 91.29 & 91.33 \\
       & Machine Tending M2 & \textbf{13.33} & \textbf{59.46} & 80.33 & 0.00 & \textemdash & \textbf{68.00} & 0.00 & \textemdash & 117.33 \\
       & Two Chambers M2 & \textbf{100.00} & \textbf{14.48} & \textbf{53.00} & 0.00 & \textemdash & 68.00 & \textbf{100.00} & 53.55 & 70.33 \\
      \cmidrule(lr){2-11}
       & Mean & \textbf{47.67} & \textbf{35.48} & \textbf{59.17} & 11.11 & 65.26 & 90.67 & 28.76 & 97.81 & 96.50 \\
      \midrule
      \multirow{6}{*}{Hard} & Parallel Shelves H3 & 0.00 & \textemdash & 77.33 & 0.00 & \textemdash & \textbf{68.00} & 0.00 & \textemdash & 69.00 \\
       & Laboratory H3 & 20.00 & \textbf{36.71} & 77.33 & \textbf{26.67} & 85.27 & 113.33 & 13.33 & 69.91 & \textbf{68.00} \\
       & Machine Tending H3 & 0.00 & \textemdash & 71.67 & 0.00 & \textemdash & \textbf{68.00} & 0.00 & \textemdash & 118.00 \\
       & Server Rack H3 & \textbf{66.67} & \textbf{29.90} & \textbf{62.00} & 0.00 & \textemdash & 68.00 & 33.33 & 62.45 & 69.00 \\
       & Two Chambers H3 & 0.00 & \textemdash & 131.00 & 0.00 & \textemdash & \textbf{68.00} & 0.00 & \textemdash & 138.00 \\
      \cmidrule(lr){2-11}
       & Mean & \textbf{17.33} & \textbf{33.30} & 83.87 & 5.33 & 85.27 & \textbf{77.07} & 9.33 & 66.18 & 92.40 \\
       \midrule
       \multicolumn{2}{@{}l}{\textbf{Overall Mean}} & \textbf{60.38} & \textbf{28.14} & \textbf{59.92} & 24.81 & 72.01 & 80.47 & 36.18 & 74.99 & 90.12 \\
      \bottomrule
    \end{tabular}%
  }
\end{table*}


\subsection{Results}
We evaluate RDUA's ability to jointly synthesize robot morphologies and control policies across manipulation tasks. As shown in Table \ref{tab:main-results}, Modular RDUA achieves an overall success rate of 60.4\%, with 92.7\%, 47.7\%, and 17.3\% success on Easy, Medium, and Hard tasks, respectively. These results demonstrate that jointly optimizing robot embodiment and control policies enables the generation of task-specific manipulators suited to different geometric and kinematic constraints. However, the substantial performance drop on Hard tasks highlights an important limitation: the agent still struggles with complex manipulation tasks in cluttered workspaces.

\vpara{Comparison with Fixed-Morphology (Franka RUA).}
To evaluate the benefits of morphology co-design over conventional robot-use agents, we compare Modular RDUA against Fixed-Morphology (Franka RUA). Modular RDUA improves overall task success from 24.8\% to 60.4\% (+35.6pp), outperforming the fixed-arm baseline across every difficulty tier (+48.0pp on Easy, +36.6pp on Medium, and +12.0pp on Hard). On constrained suites such as \textit{Assembly Line E1}, where discrete base poses cannot resolve reachability or collision limits, Franka RUA fails completely. Only in open, general-purpose workspace layouts like \textit{Laboratory H3} (26.7\% vs. 20.0\%) does the predefined 7-DoF Panda arm maintain a slight edge, confirming that structural adaptation is critical whenever task geometry diverges from standard manipulator priors.

\vpara{Comparison with Modular-Base (Ada. Franka RUA).}
To isolate mounting flexibility from full manipulator co-design, we compare Modular RDUA against Modular-Base (Adaptive Franka RUA). Allowing the agent to assemble static link modules beneath the fixed Panda arm raises overall success from 24.8\% to 36.2\% (+11.4pp), achieving full success on reach-constrained tasks like \textit{Wall Drilling E1}. However, Modular RDUA still outperforms Adaptive Franka RUA by +24.2pp overall with substantial margins on tight-clearance tasks such as \textit{Parallel Shelves M2}. This gap demonstrates that optimizing base placement alone cannot overcome intrinsic kinematic constraints of a fixed arm, such as link lengths or suboptimal joint positions.

\begin{figure}[h]
    \centering
\includegraphics[width=1.0\linewidth]{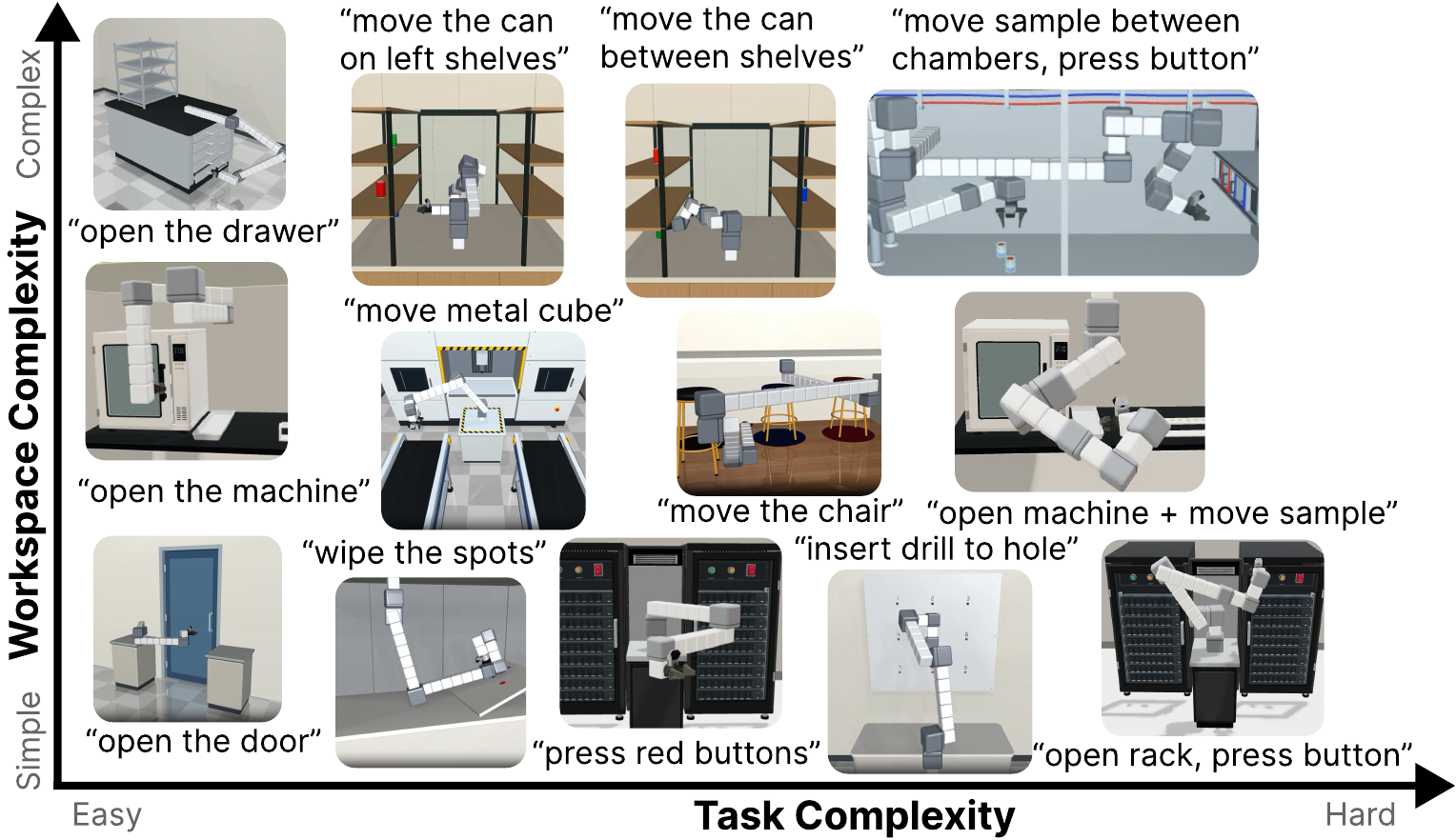}
    \caption{\textbf{Adaptive embodiment scaling.} Modular RDUA deploys compact 3-DoF arms for basic operations and adds degrees of freedom for more complex tasks.}
    \label{fig:task-adaptivity}
\end{figure}

\vpara{Execution and Resource Efficiency.}
Beyond task success, co-designing the manipulator substantially improves both execution and hardware resource efficiency. Table~\ref{tab:main-results} shows that, in terms of joint effort, Modular RDUA consistently requires lower joint effort across every difficulty tier. Across 99 matched successful episodes, Modular RDUA reduces average joint effort from 57.8 to 22.2, corresponding to a 61.7\% reduction.

Rather than generating a one-size-fits-all body, Modular RDUA scales structural complexity to task demands, with module cost rising from $47.1 \pm 12.6$ (Easy) to $59.2 \pm 13.6$ (Medium) and $83.9 \pm 29.0$ (Hard). As illustrated in Figure~\ref{fig:task-adaptivity}, the agent deploys a compact 3-DoF arm for a simple door task, but adds degrees of freedom when sample-tube transport or button-pressing is introduced. Matching embodiment complexity to task requirements thus keeps simpler designs compact while supporting more demanding tasks.

\vpara{Robustness to Layout Variations.} To evaluate robustness to workspace geometry, we measure task coverage—the number of tasks solved within each of the three layout variations. Modular co-design maintains consistently high coverage ($58.3 \pm 2.9$), whereas Adaptive Franka shows higher sensitivity to layout changes ($34.3 \pm 6.5$), and Fixed-Morphology Franka remains uniformly low ($17.3 \pm 0.6$). Jointly adapting morphology and base placements thus stabilizes performance across spatial variations, whereas base-placement flexibility alone proves inconsistent.

\subsection{Ablation Studies}

\vpara{Trial Budget Scaling.} We examine how the simulation-tool-call budget, defined as the maximum number of simulation tool invocations, affects task coverage. Under tight budgets, Franka achieves faster initial coverage due to its fixed morphology, but quickly saturates at 17.3\%. Adding mounting flexibility enables Adaptive Franka to reach 34.3\% before plateauing. Conversely, Modular RDUA improves more gradually at first as it explores design configurations, yet scales steadily with additional trials to reach 58.3\%. This sustained scaling demonstrates that morphological flexibility allows autonomous exploration to unlock solutions across a wider range of tasks.

\begin{figure}[h]
    \centering    \includegraphics[width=0.88\linewidth]{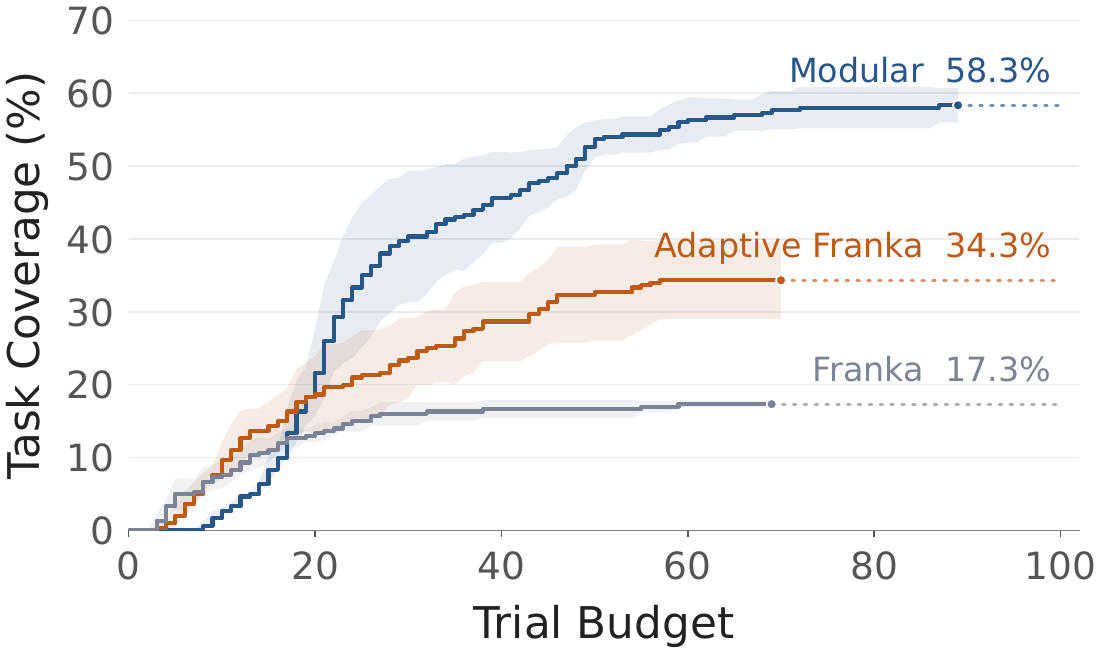}
    \caption{Task coverage under varying simulator tool call budgets}
    \label{fig:budget_scaling}
\end{figure}

\vpara{System Component Ablations.} To evaluate our core components of the RDUA system, we ablate two key components: (1) \emph{w/o Motion Planner API}, where the agent directly outputs low-level joint trajectories instead of using kinematic planning primitives, and (2) \emph{w/o Symbolic Context}, where the agent relies solely on RGB-D observations without structured spatial abstractions or ground-truth workspace geometry. As shown in Table~\ref{tab:ablation_components}, removing either component severely degrades performance across all difficulty levels. Specifically, removing the Motion Planner API reduces overall success from 60.4\% to 13.61\%, resulting in zero success on Medium and Hard tasks due to frequent collisions and kinematic infeasibility. Similarly, omitting Symbolic Context drops overall performance to 30.92\%, as inferring spatial information directly from raw RGB-D inputs introduces substantial placement and reachability errors. 

\begin{table}[h]
\centering
\small
\setlength{\tabcolsep}{3.5pt}
\caption{Ablation study on core components for modular RDUA (Success Rate \%).}
\label{tab:ablation_components}
\begin{tabular}{lcccc}
\toprule
\textbf{Method} & \textbf{Easy} & \textbf{Medium} & \textbf{Hard} & \textbf{Overall} \\
\midrule
Full System             & 92.72 & 47.67 & 17.33 & 60.4 \\
w/o Symbolic Context    & 54.88 & 20.74 & 1.33 & 30.92 \\
w/o Motion Planner API  & 30.25 & 0 & 0 & 13.61 \\
\bottomrule
\end{tabular}
\end{table}

\subsection{Case Study}

\begin{figure}[h]
    \centering
    \includegraphics[width=1.0\linewidth]{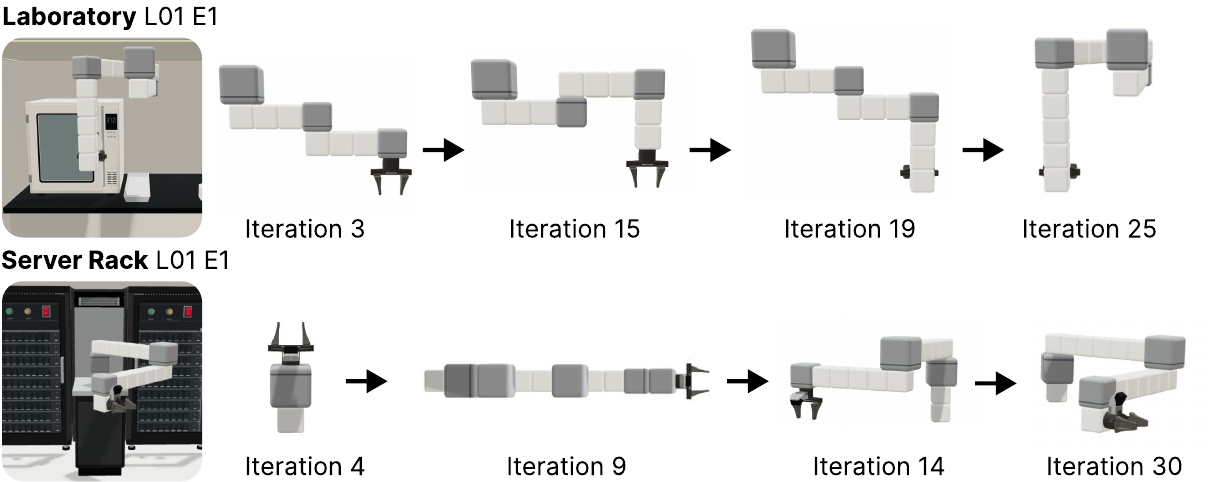}
    \caption{Evolution of manipulator morphology via RDUA.}
    \label{fig:morphology_evolution}
\end{figure}

\vpara{Emergent Morphology Adaptation. }
Figure \ref{fig:morphology_evolution} illustrates how RDUA synthesizes task-specific manipulators in two representative workspaces. The optimization follows a reach-then-refine strategy, first establishing workspace accessibility and subsequently refining the morphology to satisfy collision-avoidance and grasping constraints. In the Server Rack environment, the agent evolves a minimal stub (Iteration 4) into a linear arm to establish reachability (Iteration 9), before folding the kinematic chain to accommodate the task's trajectory requirements (Iterations 14–30). Similarly, in the Laboratory environment, the agent progressively removes wide, stepped overhangs (Iterations 3–19), producing a compact overhead hook that clears the incubator roof (Iteration 25). In both cases, the final iterations reorient the distal gripper to accommodate the target's geometric affordances.

\begin{figure}[h]
    \centering
    \includegraphics[width=1.0\linewidth]{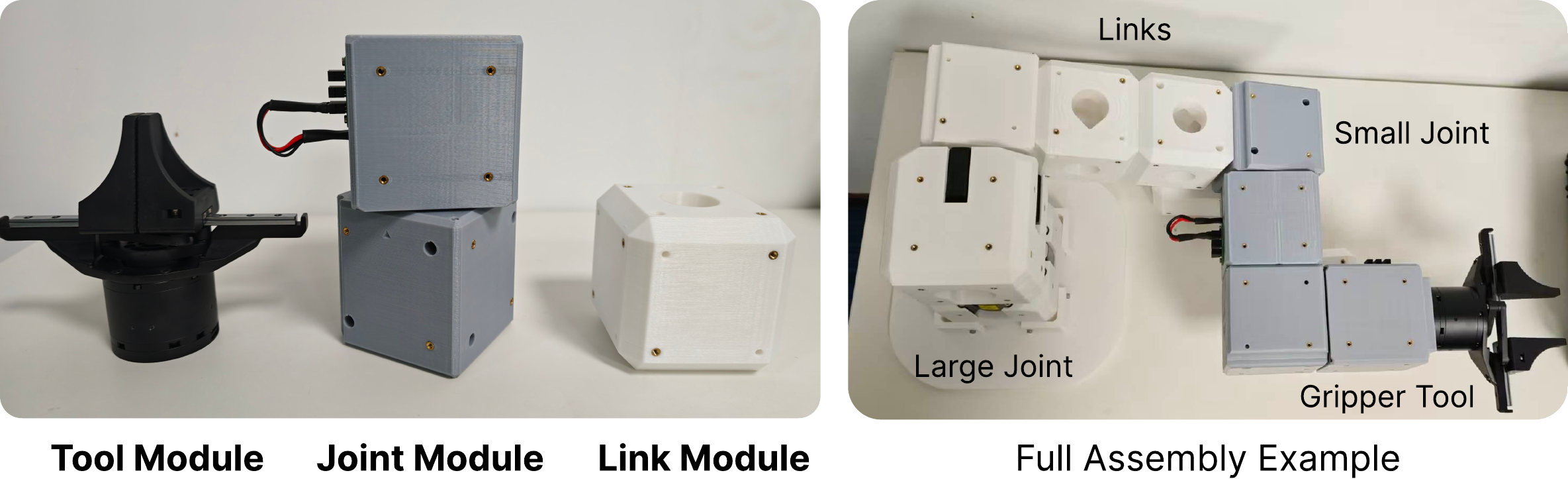}
    \caption{Physical realization of RDUA modular abstraction.}
    \label{fig:real_hardware}
\end{figure}

\vpara{From DSL to Physical Hardware.} To validate physical realizability, we map RDUA's DSL to a physical modular platform, with each module type corresponding to a standardized hardware component (Figure~\ref{fig:real_hardware}, left): passive links provide structural offsets, large and small joints provide different torque capabilities, and tool modules support task-specific end-effectors such as a parallel gripper. Figure~\ref{fig:real_hardware} (right) shows a serial manipulator rapidly assembled from an agent-generated specification.

\section{Conclusion}
In this work, we extend embodied agents from fixed morphologies to autonomous co-design and control by introducing the \emph{Robot Design-and-Use Agent (RDUA)} framework and \emph{\benchmark}. Our evaluation shows that Modular RDUA achieves a 60.4\% task success rate, outperforming fixed-body and base-adaptive baselines, while cutting average joint actuation effort by 61.7\% on \benchmark. These findings support the effectiveness of task-driven morphology adaptation and establish the RDUA system as a promising framework for autonomously designing and controlling modular manipulators across diverse tasks and workspaces.

\vpara{Limitations} 
RDUA currently relies on off-the-shelf coding agents powered by frontier models, motivating future work on distilling their spatial and physical co-design capabilities into smaller, more efficient models. Moreover, our evaluation assumes deterministic simulation and oracle real-to-sim workspace reconstruction, leaving robustness to environmental uncertainty, noisy sensory inputs, and real-world deployment with error recovery as important directions for future work.

\section*{LLM Usage Statement}
Large language models (LLMs) were employed during this study to aid in codebase implementation, benchmark asset generation, data preprocessing, visualization scripting, and manuscript copyediting. All AI-assisted outputs, including code, figures, empirical results, and claims were independently verified and revised by the authors, who take full responsibility for the final content of this work.
{
    \small
    \bibliographystyle{ieeenat_fullname}
    \bibliography{main}
}

\newpage

\clearpage
\onecolumn
\renewcommand{\thepage}{S\arabic{page}}
\setcounter{page}{1}
\begingroup
  \renewcommand{\twocolumn}[1][]{#1}
  \maketitlesupplementary
\endgroup

\captionsetup{hypcap=false}

\appendix
\section{Benchmark Details}
\label{sec:benchmark_details}

\subsection{Workspace Environment}
A workspace is defined by two DSL files, layout and style. Layout specifies the fixture geometry, clearance, and target poses. Style specifies the visual appearance of the fixtures, including color, texture, and material properties. Figure~\ref{fig:suppl_door_dsl} shows how the two files work together. Each workspace has three layouts that share the same tasks and visual style. Layouts vary fixture positions, clearance, target poses, or mounts. For example, Parallel Shelves varies shelf depth and vertical clearance independently. Figure~\ref{fig:suppl_layouts} shows all 30 layouts in \benchmark.

\begin{center}
\begin{minipage}{\linewidth}
  \newsavebox{\doorDSLBox}
  \setlength{\fboxsep}{8pt}
  \setlength{\fboxrule}{0.4pt}
  \lstset{
    basicstyle=\ttfamily\fontsize{8.5}{10}\selectfont,
    columns=fullflexible,
    keepspaces=true,
    showstringspaces=false,
    aboveskip=0pt,
    belowskip=0pt,
    morekeywords={id,layout,styles,style_key},
    keywordstyle=\color{cvprblue!65!black}\bfseries,
  }
  \begin{lrbox}{\doorDSLBox}
  \begin{minipage}{\dimexpr\linewidth-2\fboxsep-2\fboxrule\relax}
    \begin{minipage}[t]{0.48\linewidth}
      \textcolor{cvprblue!55!black}{\ttfamily\bfseries layout}\par
      \smallskip
      {\color{cvprblue!40}\hrule}
      \medskip
\begin{lstlisting}
id: layout03
workspace_type: door
layout:
  ground:
    id: floor
    style_key: floor
    size_m: [8.4, 6.8, 0.1]
    pose:
      position_m: [0.0, -0.55, -0.05]
  walls:
    - id: wall_right
      style_key: wall
      size_m: [3.68, 2.6, 0.18]
      pose:
        position_m: [2.36, 0.0, 1.3]
        quaternion_wxyz:
          [0.7071067811865476,
           0.7071067811865475, 0.0, 0.0]
fixtures:
  - id: door
    type: mesh
    style_key: door_horizontal
    pose:
      position_m: [0.0, 0.0, 0.0]
      quaternion_wxyz: [1.0, 0.0, 0.0, 0.0]
    initial_joints_rad:
      door_hinge: 0.0
mounts:
  - id: m1
    target: wall_right
    position_m: [-1.36, -0.25, 0.09]
    quaternion_wxyz: [1.0, 0.0, 0.0, 0.0]
\end{lstlisting}
    \end{minipage}\hfill
    \begin{minipage}[t]{0.48\linewidth}
      \textcolor{cvprblue!55!black}{\ttfamily\bfseries style}\par
      \smallskip
      {\color{cvprblue!40}\hrule}
      \medskip
\begin{lstlisting}
id: style01
workspace_type: door
styles:
  floor:
    color_rgba: [1.0, 1.0, 1.0, 1.0]
    texture:
      path: ../textures/texture.png
      repeat: [8.4, 6.8]
    material:
      reflectance: 0.3
      roughness: 0.18
      specular: 0.5
  wall:
    color_rgba: [0.91, 0.9, 0.87, 1.0]
  door_horizontal:
    asset:
      path: ../assets/004
lighting:
  ambient: [0.25, 0.25, 0.25]
  points:
    - position_m: [-2.0, -3.0, 4.5]
      color: [0.22, 0.215, 0.2]
      shadow: false
    - position_m: [3.0, -1.0, 3.3]
      color: [0.14, 0.15, 0.16]
      shadow: false
\end{lstlisting}
    \end{minipage}
  \end{minipage}
  \end{lrbox}
  \noindent\fcolorbox{cvprblue!45!black}{cvprblue!4}{\usebox{\doorDSLBox}}
  \captionof{figure}{\textbf{Door workspace DSL example} (\texttt{layout03} and \texttt{style01}). The \texttt{style\_key} fields link the floor and wall geometry to their surface settings and select the horizontal-pull door asset. The layout sets the door's initial hinge angle and locates mount \texttt{m1} relative to the right wall.}
  \label{fig:suppl_door_dsl}
\end{minipage}
\end{center}

\clearpage

\begin{center}
  \includegraphics[width=\linewidth]{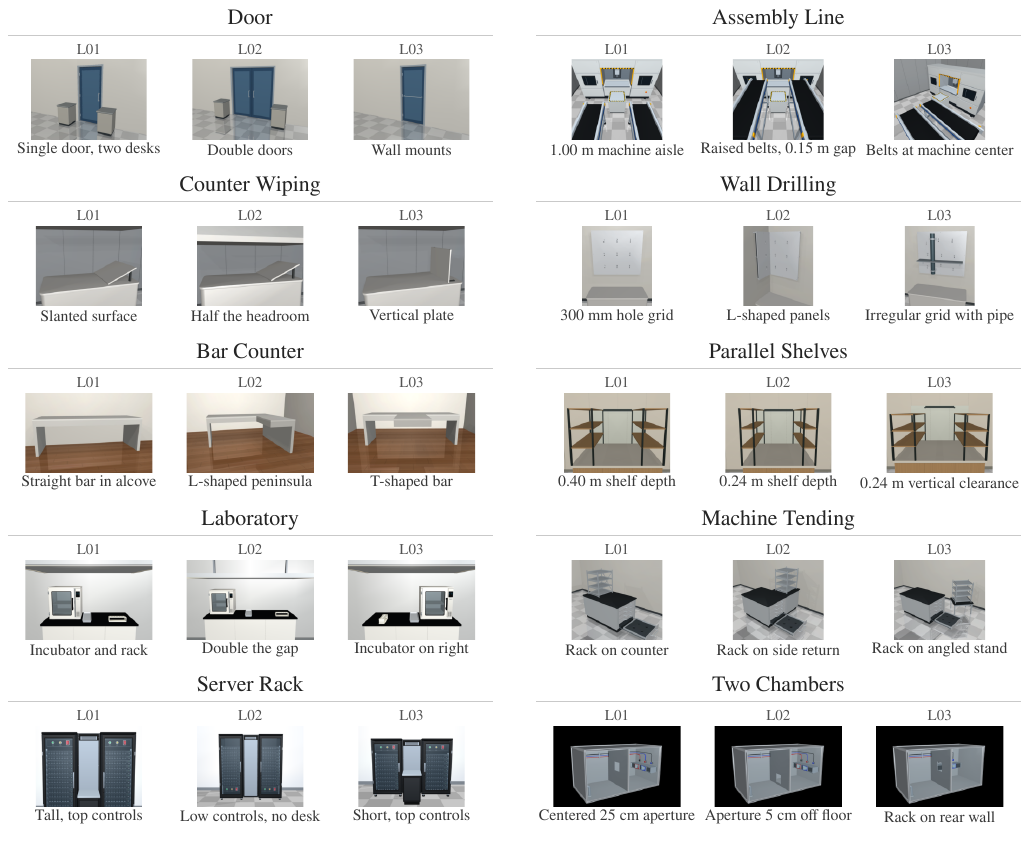}
  \captionof{figure}{\textbf{Workspace layout catalogue.} Each workspace shows three variations of layout L01--L03.}
  \label{fig:suppl_layouts}
\end{center}

\subsection{Task Statistics}
\benchmark{} contains 100 tasks in 20 suites. Easy has 40 tasks in 9 suites, Medium has 33 in 6, and Hard has 27 in 5. The three layouts yield 300 task--layout instances and 60 suite--layout runs per method. Table~\ref{tab:suppl_task_catalogue} lists the task instructions.

Figure~\ref{fig:suppl_task_counts} groups workspaces by the clearance and obstacles along the robot's approach to task targets. In \emph{open-approach} workspaces (Door, Assembly Line, and Bar Counter), the robot typically reaches targets from an open floor area or aisle. In \emph{fixture-limited} workspaces (Counter Wiping, Wall Drilling, Laboratory, Machine Tending, and Server Rack), nearby surfaces, housings, doors, or drawers constrain the approach around individual targets. In \emph{shelves and dividers} (Parallel Shelves and Two Chambers), shelves or partitions divide the workspace into distinct regions, so access depends on the clearance between shelf levels or through a divider opening.

In addition, Figure \ref{fig:suppl_task_counts}b shows the distribution of tasks by difficulty for each workspace. The three layouts of each workspace share the same tasks, so the counts are identical across layouts. We designed the tasks to cover diverse manipulation skills, including pick-and-place, pushing, wiping, drilling, and button pressing. The tasks also vary in difficulty by the number of manipulation steps.

\begin{center}
  \includegraphics[width=\linewidth]{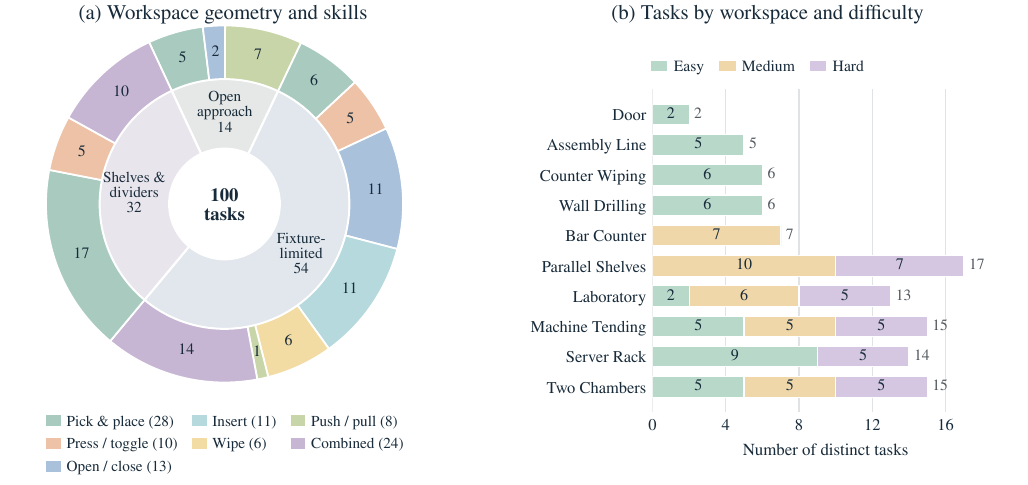}
  \captionof{figure}{\textbf{Distribution of the 100 benchmark tasks.} In (a), the inner ring groups tasks by workspace geometry and the outer ring breaks each group down by skill family. In (b), counts of tasks by difficulty for each workspace.}
  \label{fig:suppl_task_counts}
\end{center}

\begin{center}
\begin{minipage}{\linewidth}
  \newsavebox{\doorHardwareDSLBox}
  \setlength{\fboxsep}{8pt}
  \setlength{\fboxrule}{0.4pt}
  \lstset{
    basicstyle=\ttfamily\fontsize{8.5}{10}\selectfont,
    columns=fullflexible,
    keepspaces=true,
    showstringspaces=false,
    aboveskip=0pt,
    belowskip=0pt,
    morekeywords={root_module,modules,connections,initial_pose_rad,robots,mounts,mount},
    keywordstyle=\color{cvprblue!65!black}\bfseries,
  }
  \begin{lrbox}{\doorHardwareDSLBox}
  \begin{minipage}{\dimexpr\linewidth-2\fboxsep-2\fboxrule\relax}
    \begin{minipage}[t]{0.53\linewidth}
      \textcolor{cvprblue!55!black}{\ttfamily\bfseries robot}\par
      \smallskip
      {\color{cvprblue!40}\hrule}
      \medskip
\begin{lstlisting}
grid_unit: 0.01
root_module: base
modules:
  - {id: base, type: arm, size_units: [1, 1, 1]}
  - {id: j1, type: joint, profile: robstride03,
     rotation_face: +z}
  - {id: l1, type: arm, size_units: [7, 1, 1]}
  - {id: j2, type: joint, profile: robstride03,
     rotation_face: -z}
  - {id: l2, type: arm, size_units: [7, 1, 1]}
  - {id: j3, type: joint, profile: robstride03,
     rotation_face: +z}
  - {id: elbow, type: arm, size_units: [1, 1, 1]}
  - {id: hand, type: tool,
     profile: parallel_gripper, mount_face: -x,
     mount_twist_deg: 90}
connections:
  - {a: base:+z, b: j1:-z}
  - {a: j1:+z, b: l1:-z}
  - {a: l1:+x, b: j2:-x}
  - {a: j2:-z, b: l2:+z}
  - {a: l2:+x, b: j3:-x}
  - {a: j3:+z, b: elbow:-z}
  - {a: elbow:+x, b: hand:-x}
initial_pose_rad:
  j1: -1.57079632679
  j2: -1.57079632679
  j3: 0.0
\end{lstlisting}
    \end{minipage}\hfill
    \begin{minipage}[t]{0.43\linewidth}
      \textcolor{cvprblue!55!black}{\ttfamily\bfseries mount}\par
      \smallskip
      {\color{cvprblue!40}\hrule}
      \medskip
\begin{lstlisting}
robots:
  arm:
    robot: robot
    mounts:
      base:
        role: primary
        robot_face: base:-z
        mount: m1
\end{lstlisting}
    \end{minipage}
  \end{minipage}
  \end{lrbox}
  \noindent\fcolorbox{cvprblue!45!black}{cvprblue!4}{\usebox{\doorHardwareDSLBox}}
  \captionof{figure}{\textbf{Door robot and mount DSL example} (\texttt{layout01}). The robot DSL specifies the modules, connections, and initial joint angles. The mount DSL attaches the robot's \texttt{base:-z} face to mount \texttt{m1} on the left desk.}
  \label{fig:suppl_door_hardware_dsl}
\end{minipage}
\end{center}

\section{Hardware Design}
\label{sec:suppl_hardware_design}

The Modular RDUA experiments use a library of interchangeable tools, rigid links, and revolute joint modules. Figure~\ref{fig:suppl_door_hardware_dsl} shows an example of the robot and mount DSLs for the Modular RDUA design that opened and closed the door in \texttt{layout01}.

\vpara{Tool Profiles.}
The parallel gripper is based on the Piper hand and uses two sliding jaws controlled by a single open/close command. Two custom tools provide task-specific contact geometry. The wiping tool uses a circular pad with a diameter of 100\,mm. The drill insertion tool uses a cylindrical rod with a diameter of 20\,mm that extends 51\,mm beyond the chuck. Both tools are rigidly mounted to the wrist and are passive in simulation.

\vpara{Link Modules.}
Rigid links are assembled from cubic modules with a 10\,cm edge length. The agent can join these cubes face to face to vary link dimensions in 10\,cm increments.

\vpara{Joint Modules.}
We use two actuated joint profiles based on commercial actuators to capture the trade-off between housing size and torque capacity. The smaller joint module is based on CyberGear actuator with a 10\,cm cubic housing, a rated torque of \(4\,\mathrm{N\,m}\), and a simulated torque limit of \(12\,\mathrm{N\,m}\). The larger joint module is based on RobStride 03 with a 13\,cm cubic housing, a rated torque of \(20\,\mathrm{N\,m}\), and a simulated torque limit of \(60\,\mathrm{N\,m}\). Although the experiments only use these two actuated profiles, the simulation platform supports custom profiles that specify module dimensions, mass, and torque limits.

\section{Experiment Details}
\label{sec:suppl_experiment_details}

Each design run covers one suite in one layout and produces a shared embodiment configuration and one controller per task. The run has a wall-clock time limit and a trial budget shared across the suite. Each trial uses one simulator call to test a candidate embodiment and controller on a single task, subject to a per-episode limit on simulated time. The agent uses feedback on task success, playback, and execution log to refine the embodiment and controllers between trials. Table~\ref{tab:suppl_budgets} lists the limits by difficulty levels.

\begin{center}
  \captionof{table}{\textbf{Configured budgets for the experiments.} The controller updates every 20\,ms of simulated time (50\,Hz control step).}
  \label{tab:suppl_budgets}
  \small
  \begin{tabular}{@{}lrrrr@{}}
    \toprule
    Difficulty & Design Time & Simulator Calls & Simulated Time per Episode & Control Steps per Episode \\
    \midrule
    Easy   & 1\,h & 100 & 30\,s & 1{,}500 \\
    Medium & 1\,h & 200 & 60\,s & 3{,}000 \\
    Hard   & 1\,h & 500 & 90\,s & 4{,}500 \\
    \bottomrule
  \end{tabular}
\end{center}

\section{Token, Tool Call, Cost, and Time Usage}
\label{sec:suppl_usage}

\begin{center}
  \captionof{table}{\textbf{Resource usage by method and difficulty.} Exploration time is the mean wall-clock duration per design run. Execution time is the mean simulated time to reach the goal in successful final scoring episodes. Token and cost averages use runs with complete token records. Estimated inference costs use GPT-6.1-sol rates of \$2.00 for uncached input, \$0.10 for cached input, and \$10.00 for output per million tokens.}
  \label{tab:suppl_search_usage}
  \small
  \setlength{\tabcolsep}{6pt}
  \begin{tabular}{@{}llrrrrrr@{}}
    \toprule
    & & \multicolumn{2}{c}{Simulator calls}
    & \multicolumn{2}{c}{Model usage}
    & \multicolumn{2}{c}{Time budget usage} \\
    \cmidrule(lr){3-4}\cmidrule(lr){5-6}\cmidrule(l){7-8}
    Method & Difficulty
    & \multicolumn{1}{c}{\shortstack{Median calls\\per design run}}
    & \multicolumn{1}{c}{\shortstack{Calls per\\assigned task}}
    & \multicolumn{1}{c}{\shortstack{Mean tokens\\per task}}
    & \multicolumn{1}{c}{\shortstack{Mean cost per\\design run (USD)}}
    & \multicolumn{1}{c}{\shortstack{Exploration\\time (min)}}
    & \multicolumn{1}{c@{}}{\shortstack{Execution\\time (s)}} \\
    \midrule
    Franka          & Easy   & 13   & 4.47  & 1,182,255 & \$1.01 & 34.8 & 15.4 \\
                    & Medium & 27   & 4.94  & 1,678,051 & \$1.73 & 47.1 & 26.7 \\
                    & Hard   & 21   & 3.07  & 1,213,933 & \$1.21 & 37.0 & 31.6 \\
    \addlinespace
    Adaptive Franka & Easy   & 23   & 6.66  & 1,312,430 & \$1.55 & 36.5 & 14.1 \\
                    & Medium & 43   & 7.30  & 2,097,031 & \$3.09 & 46.8 & 32.6 \\
                    & Hard   & 34   & 5.88  & 1,981,707 & \$3.67 & 47.7 & 46.0 \\
    \addlinespace
    Modular RDUA    & Easy   & 28   & 6.69  & 1,080,445 & \$0.94 & 20.4 & 15.4 \\
                    & Medium & 61.5 & 11.25 & 2,658,852 & \$2.54 & 54.4 & 30.5 \\
                    & Hard   & 57   & 10.48 & 3,457,596 & \$2.91 & 57.3 & 53.7 \\
    \bottomrule
  \end{tabular}
\end{center}

Table~\ref{tab:suppl_search_usage} shows that simulator use increases with embodiment flexibility at every difficulty level. On Medium tasks, the median rises from 27 calls per design run for Franka to 43 for Adaptive Franka and 61.5 for Modular RDUA. A more flexible embodiment gives the agent more candidate designs to validate, and simulation can reject a design before it executes a single control step. 

On Easy tasks, Modular RDUA made more simulator calls than either Franka baseline but used fewer tokens per task and had the lowest mean inference cost and exploration time (\$0.94 and 20.4\,min per run). One possible explanation is that choosing an arm that fits the workspace resolves straightforward reach or clearance constraints early, reducing the need for controller revisions. On Medium and Hard tasks, Modular RDUA used the most tokens per task and spent the longest exploring. Coordinating embodiment and control across several manipulation steps may require more iterations of design and debugging.

\section{Co-design Trajectories}
\label{sec:suppl_codesign_trajectories}

We trace the decision made by the agent at every simulator tool call in 60 Modular RDUA runs. Each call tests a candidate on one task. An embodiment change occurs when the submitted robot or mount configuration differs from the previous call, including when the agent returns to an earlier design. We compare parsed robot and mount DSL and ignore the order of module and connection declarations. 

\par\smallskip
{\centering
  \includegraphics[width=\linewidth]{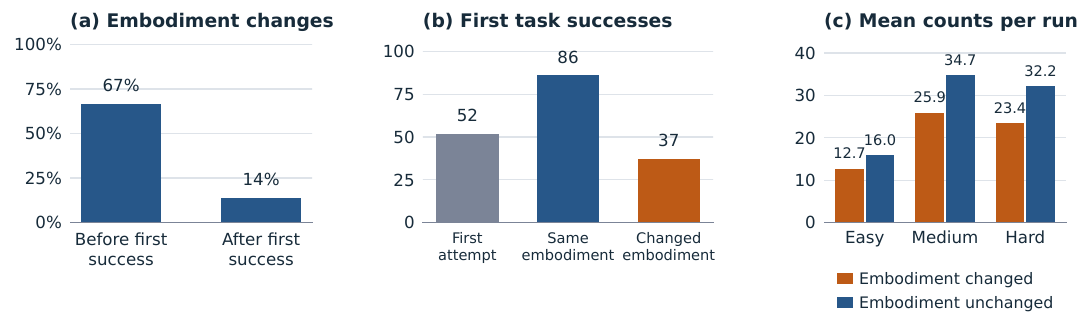}\par
  \captionof{figure}{\textbf{Embodiment changes and first task successes.}
  (a) How often the agent switched embodiments before and after it first solved a task in a run. 
  (b) First successful call per task--layout instance. For retries, we compare the embodiment with the one used on the prior attempt at that task.
  (c) Mean counts of comparable transitions per run, by difficulty. }
  \label{fig:suppl_codesign_summary}
\par}
\smallskip

\vpara{First success triggers an explore-to-exploit shift.}
Figure~\ref{fig:suppl_codesign_summary}a reveals an emergent two-phase search dynamic: the fraction of simulator calls involving an embodiment change drops sharply from 67\% before the first task success to 14\% afterward. Rather than continuously altering hardware throughout a run, the agent front-loads morphological exploration to establish a workspace-compatible design, then anchors on that validated embodiment to exploit it via controller refinement and multi-task extension.

\vpara{Retry successes are predominantly control-driven rather than morphological.}
While 52 tasks are solved on the first attempt, 86 of the 123 retry successes (70\%) emerge on the same embodiment as the preceding failed trial, compared to 37 (30\%) that follow a redesign (Fig.~\ref{fig:suppl_codesign_summary}b). This asymmetry indicates that most initial failures stem from control-side errors—such as grasp alignment or trajectory sequencing—rather than hardware infeasibility. Crucially, the agent distinguishes between the two: it resolves control bottlenecks in software first and reserves morphological changes for the minority of cases where kinematic reachability or clearance genuinely blocks progress.

\vpara{Co-design effort scales proportionally across difficulty tiers.}
Absolute embodiment changes roughly double from Easy (12.7) to Medium (25.9) and Hard (23.4) runs (Fig.~\ref{fig:suppl_codesign_summary}c), yet the proportion of calls modifying the embodiment remains tightly bounded between 42\% and 44\% across all tiers (with unchanged-embodiment calls scaling similarly from 16.0 to 34.7 and 32.2). Harder workspaces therefore do not induce aimless hardware thrashing; instead, the agent maintains a stable balance between morphological and control iteration as total search length grows.

\vpara{Multi-task redesigns induce transient regressions that are consistently recovered.}
Adapting an embodiment to unlock a new task frequently invalidates controllers tuned for earlier tasks, making the task success coverage non-monotonic. Across the 47 runs with at least one logged success, cumulative coverage temporarily exceeded current-embodiment coverage in 25 runs (53\%; \crefrange{fig:suppl_codesign_trajectories_easy}{fig:suppl_codesign_trajectories_hard}). For instance, in \textit{Server Rack H3} (Layout~02; Fig.~\ref{fig:suppl_codesign_trajectories_hard}), a step-24 redesign raised cumulative coverage to five tasks while dropping current-embodiment coverage to one, before controller re-adaptation restored all five by step~48. Notably, in all 47 successful runs, the agent ultimately recovered every prior success on the final embodiment, confirming that these regressions represent temporary controller-alignment overhead rather than irreducible hardware trade-offs.

\clearpage
\begin{center}
  \includegraphics[width=\linewidth]{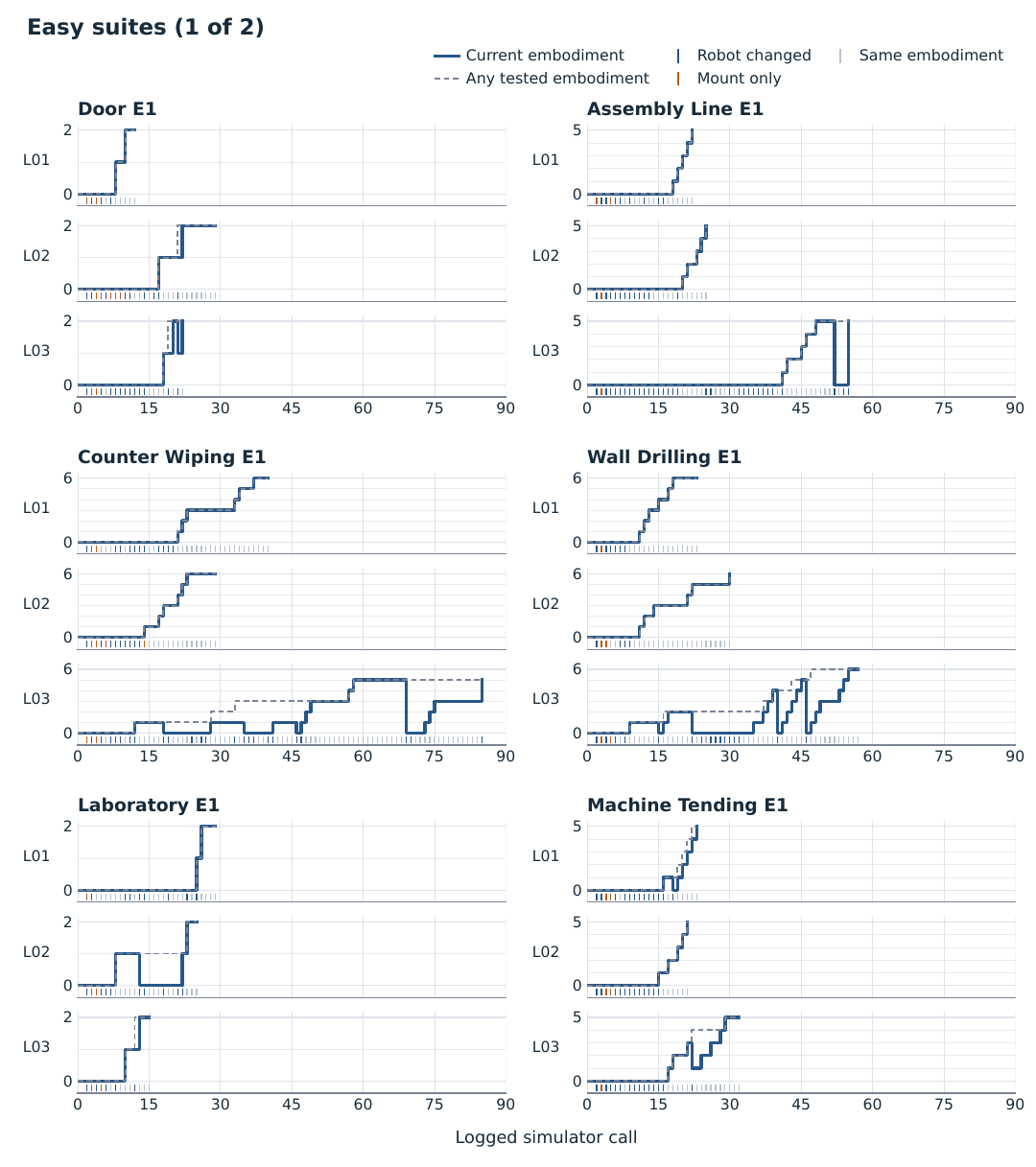}
  \captionof{figure}{\textbf{Co-design trajectories for Easy suites (1 of 2).}
  The solid curve counts distinct tasks solved on the current configuration, including successes from earlier visits to it. The dashed curve counts tasks solved on any configuration so far. Marks below zero compare the embodiment with the previous call (i.e. embodiment, or controller change).}
  \label{fig:suppl_codesign_trajectories_easy}
\end{center}

\clearpage
\begin{center}
  \includegraphics[width=\linewidth]{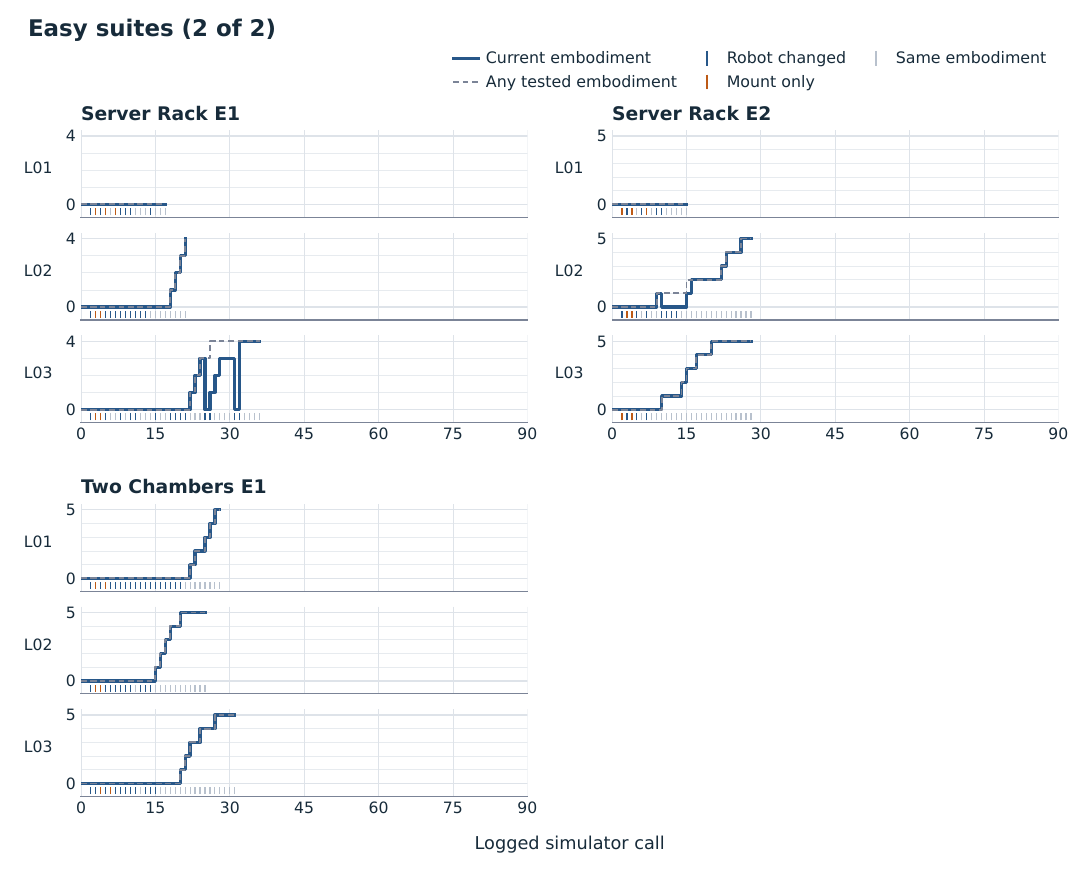}
  \captionof{figure}{\textbf{Co-design trajectories for Easy suites (2 of 2).}}
\end{center}

\clearpage
\begin{center}
  \includegraphics[width=\linewidth]{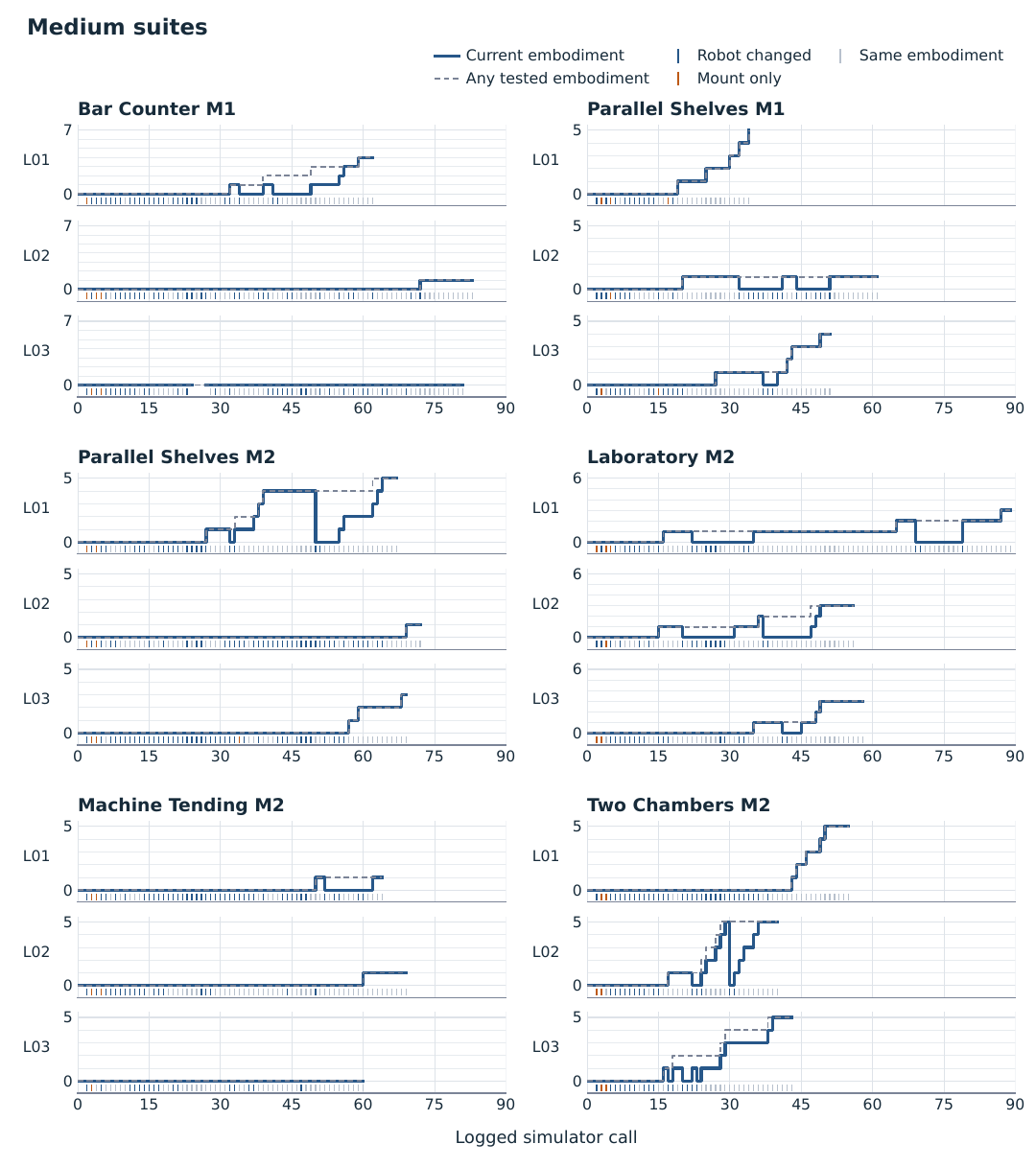}
  \captionof{figure}{\textbf{Co-design trajectories for all six Medium suites.}}
  \label{fig:suppl_codesign_trajectories_medium}
\end{center}

\clearpage
\begin{center}
  \includegraphics[width=\linewidth]{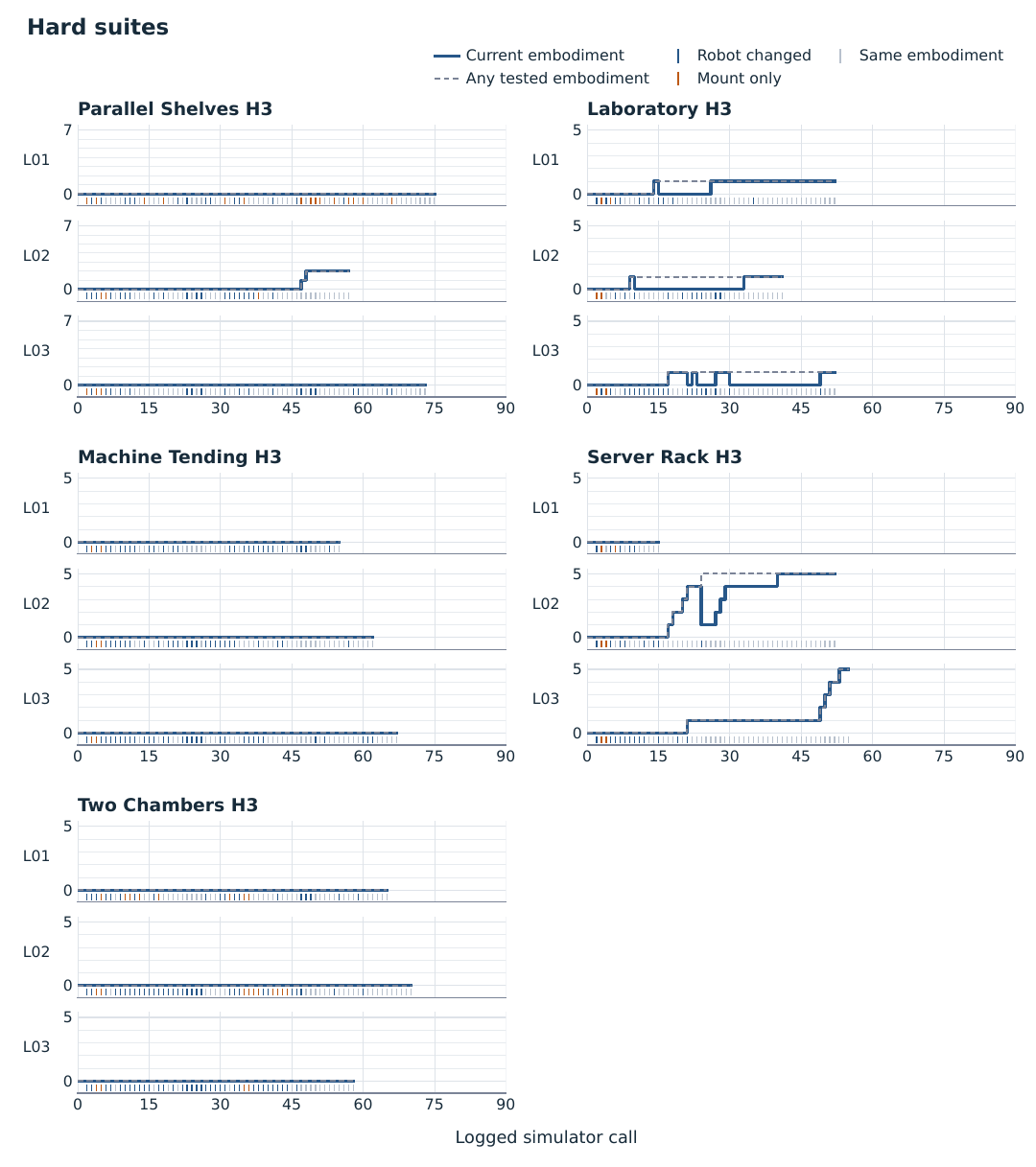}
  \captionof{figure}{\textbf{Co-design trajectories for all five Hard suites.}}  
  \label{fig:suppl_codesign_trajectories_hard}
\end{center}

\clearpage
\section{Case Studies}
\label{sec:suppl_cases}

Figure~\ref{fig:suppl_case_studies} shows four case studies. The Server Rack and Machine Tending tasks compare Franka, Adaptive Franka, and Modular RDUA to show when a base shift suffices and when arm geometry limits clearance. The two Laboratory layouts compare Franka and Modular RDUA as the distance between fixtures increases.

\vpara{Server Rack.} 
The elevated buttons require the arm to reach upward while still being able to swing the door shut. The fixed Franka cannot reach the controls and leaves the door open. Adaptive Franka solves this by raising its pedestal, while Modular RDUA reaches the same controls by changing its arm structure. This shows that simple reachability limits in open spaces can be solved by either moving the base or redesigning the arm.

\vpara{Machine Tending.} 
Pushing the red battery into the narrow shelf restricts both gripper angle and arm clearance. Both Franka and Adaptive Franka fail to make contact, as shifting the base alone cannot overcome the fixed arm's shape inside a tight space. Modular RDUA adapts its joint layout to enter the shelf cleanly and push the battery to the target, showing that arm redesign is necessary when workspace clearance is tight.

\vpara{Laboratory.} 
On the compact benchtop (Layout~01), Franka grasps, transfers, and seats the tube. Modular RDUA remains stationary while searching for a valid pickup motion and reaches the time limit. With a wider gap between fixtures (Layout~02), Franka fails to seat the tube even with two arms. Modular RDUA uses a single arm with adjusted link lengths and joint placement to bridge the gap and seat the tube.

\begin{center}
  \includegraphics[width=\linewidth]{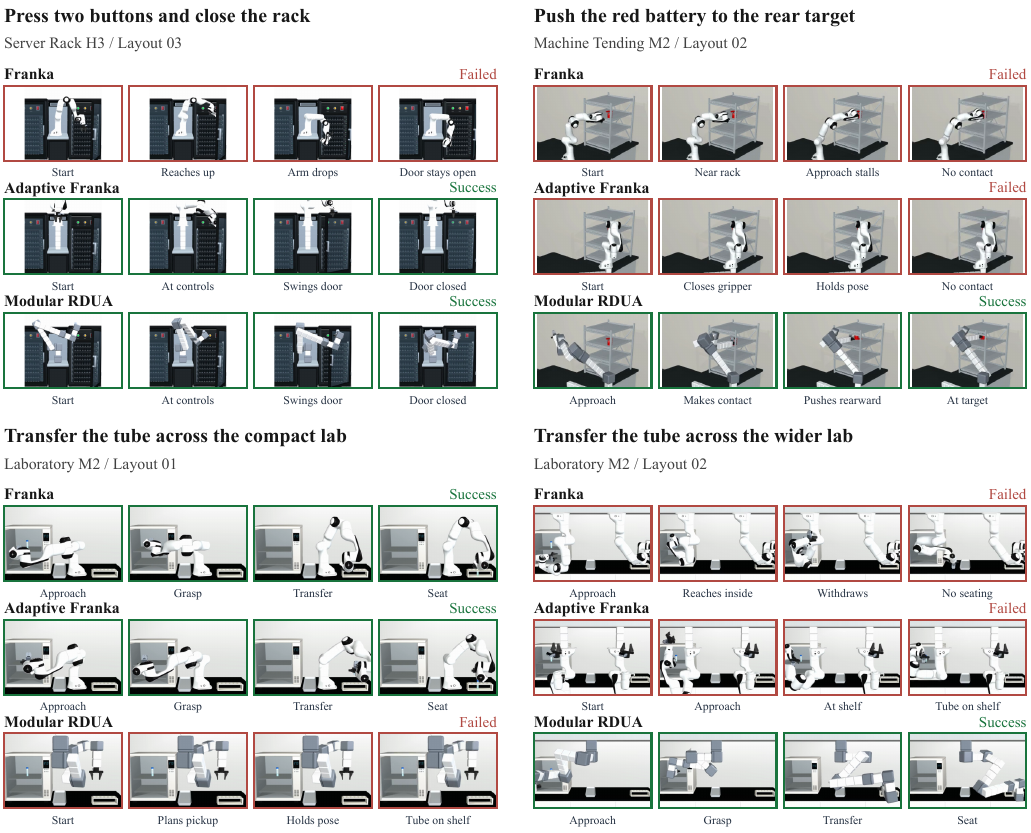}
  \captionof{figure}{\textbf{Four matched case studies.} Top left and top right show Server Rack and Machine Tending with Franka, Adaptive Franka, and Modular RDUA. Bottom left and bottom right show the compact and wider Laboratory layouts with Franka and Modular RDUA.}
  \label{fig:suppl_case_studies}
\end{center}

\clearpage
\begingroup
\raggedbottom
\section{Analysis of System Ablations}
\label{sec:suppl_system_ablations}

Figure~\ref{fig:suppl_system_ablations} contrasts the full system against two ablations that isolate complementary components in robotic co-design: removing symbolic workspace DSLs (\textit{RGB-D only}, which retains the motion planner API) and removing the motion planner API (\textit{without motion planner API}, which retains full symbolic and RGB-D context but requires direct low-level joint control).

\vpara{Failure modes of RGB-D only input.}
Without symbolic descriptions, the controller must infer both object geometry and task semantics directly from raw observations, exposing two distinct failure modes. First, \emph{geometric imprecision compounds}: in Parallel Shelves (Fig.~\ref{fig:suppl_system_ablations}a), fitting the can's center from noisy depth points and applying a fixed grasp offset causes the gripper to tip the can during approach; because the controller program lacks grasp verification, it proceeds blindly and times out with the can lying on its side. Second, \emph{missing semantic grounding breaks precision and sequencing tasks}: in Server Rack (Fig.~\ref{fig:suppl_system_ablations}c), the absence of explicit button poses forces reliance on preset joint sweeps that never register a valid press, while in Two Chambers (Fig.~\ref{fig:suppl_system_ablations}d), misassociating cable endpoints with nearby button caps in the image causes an out-of-order press and immediate task rejection. By contrast, Laboratory (Fig.~\ref{fig:suppl_system_ablations}b) delineates the boundary where raw perception suffices: an unobstructed tube and regularly spaced rack slots provide enough geometric regularity for control program based on RGB-D perception to complete both transfers.

\vpara{Failure modes without the motion planner API.}
Removing the motion planner API reveals that exact task-space targets are insufficient when the agent must synthesize low-level joint trajectories directly. Even with full symbolic context, generated joint controllers fail to reliably resolve inverse kinematics and collision-free approaches: in Parallel Shelves (Fig.~\ref{fig:suppl_system_ablations}a), the arm stalls outside the shelf bay before reaching the pickup pose, leaving the can untouched. Notably, in Laboratory (Fig.~\ref{fig:suppl_system_ablations}b)---a task that even the \textit{RGB-D only} ablation solves---the arm reaches the rack vicinity but fails to execute either tube placement. This contrast underscores that high-level symbolic grounding and a reliable kinematic abstraction are jointly necessary: the former specifies \emph{what} to manipulate and in what order, while the latter makes precise multi-stage execution tractable.

\par\medskip
{\centering
  \includegraphics[width=\linewidth,height=.53\textheight,keepaspectratio]{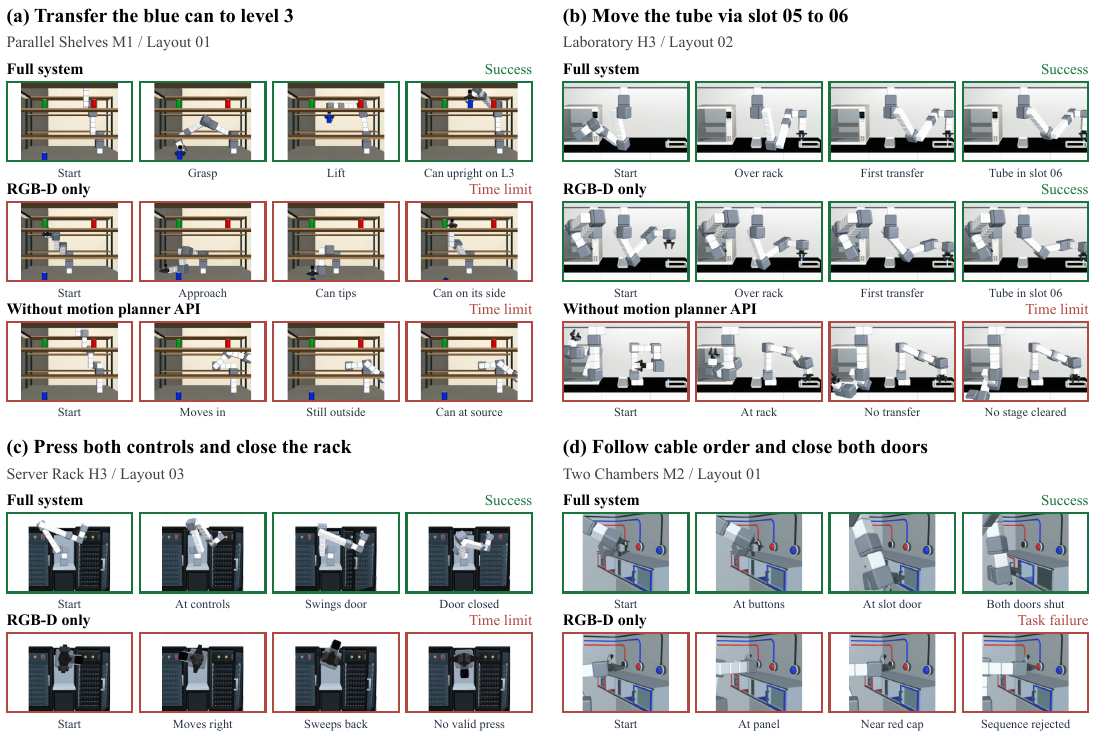}\par
  \captionof{figure}{Four matched case studies for the system ablations.}
  \label{fig:suppl_system_ablations}
\par}

\clearpage
\endgroup

\clearpage
\section{Roadmap for Real-World Deployment of Modular Manipulator Co-Design}

Realizing autonomous modular manipulator co-design in physical environments decomposes into three stages. \textbf{This work focuses on Stage~2 (Agentic Co-Design)}, whereas Stages~1 and~3 lie outside the scope of the current paper and define a concrete roadmap for future work:

\begin{enumerate}
    \item \textbf{Stage 1: Real2Sim Workspace Reconstruction.}
    The deployment pipeline begins by capturing the target physical workspace using multi-view RGB (or RGB-D) imagery. Recent 3D reconstruction, articulated object modeling, and open-vocabulary scene-understanding methods can reconstruct 3D fixture geometry, manipulable objects, and admissible mounting surfaces into a simulation-ready digital twin (e.g., structured workspace and task DSLs). Because our RGB-D-only ablation demonstrates that raw, ungrounded depth observations lead to compounding geometric and semantic errors (Sec.~\ref{sec:experiments}), advancing geometric and semantic grounding in Real2Sim reconstruction is a key prerequisite for reliable downstream co-design

    \item \textbf{Stage 2: Agentic Co-Design in Simulation}
    Given the reconstructed simulation environment, the RDUA framework operates safely \emph{in silico} to explore the combinatorial hardware design space and synthesize a task-specific embodiment, mounting pose, and control policy. Conducting iterative trial-and-error in simulation, backed by automated DSL compilation, collision diagnostics, and visual playback, avoids the prohibitive time cost, mechanical wear, and safety risks of physically prototyping dozens of candidate manipulators.

    \item \textbf{Stage 3: Sim2Real Hardware Assembly and Control Transfer.}
    Once simulation converges on a validated design, the final stage transfers both hardware and control to the physical workspace:
    \begin{itemize}
        \item \emph{Rapid Physical Assembly:} Because RDUA's robot and mount DSLs correspond directly to standardized, grid-aligned link, joint, and tool modules (Fig.~\ref{fig:real_hardware}), the synthesized manipulator can be rapidly assembled and mounted using reusable modules without custom fabrication.
        \item \emph{Context-Guided Closed-Loop Execution:} While the synthesized control program provides a verified task-level blueprint, encoding end-effector waypoints, grasp ordering, and collision-free motion primitives, direct open-loop execution in the real world is vulnerable to calibration offsets, contact dynamics mismatches, and unexpected object shifts. Instead, the simulation-generated controller program can serve as structured execution context for a real-world Robot-Use Agent (e.g., a VLM- or VLA-backed policy). By conditioning an online perception-and-control agent on the verified simulation program and its kinematic digital twin, the physical robot can preserve the high-level strategy discovered during co-design while leveraging live visual and proprioceptive feedback for local alignment and error recovery.
    \end{itemize}
\end{enumerate}

\section{Task Catalogue}
\label{sec:suppl_catalogue}

The catalogue groups suites by workspace and numbers the 100 tasks in order.

\begingroup
\small
\setlength{\tabcolsep}{5pt}
\renewcommand{\arraystretch}{1.04}
\begin{longtable}{@{}>{\raggedleft\arraybackslash}p{.04\textwidth}
                        >{\raggedright\arraybackslash}p{.36\textwidth}
                        >{\raggedright\arraybackslash}p{\dimexpr.60\textwidth-4\tabcolsep\relax}@{}}
  \caption{Canonical task instructions grouped by workspace across all 20 suites.}
  \label{tab:suppl_task_catalogue} \\
  \toprule
  \textbf{No.} & \textbf{Task ID} & \textbf{Canonical instruction} \\
  \midrule
  \endfirsthead
  \caption[]{Canonical task instructions (continued).} \\
  \toprule
  \textbf{No.} & \textbf{Task ID} & \textbf{Canonical instruction} \\
  \midrule
  \endhead
  \bottomrule
  \endfoot
\addlinespace[4pt]
\multicolumn{3}{@{}l@{}}{\textbf{Door}}\\*
\multicolumn{3}{@{}l@{}}{\quad\texttt{suite01-easy-1}\enspace\textit{Door 1}}\\*
1 & \texttt{close\_\allowbreak{}door} & Close the door fully. \\
2 & \texttt{open\_\allowbreak{}door} & Open the door fully. \\
\addlinespace[4pt]
\multicolumn{3}{@{}l@{}}{\textbf{Assembly Line}}\\*
\multicolumn{3}{@{}l@{}}{\quad\texttt{suite02-easy-1}\enspace\textit{Assembly Line 1}}\\*
3 & \texttt{move\_\allowbreak{}box\_\allowbreak{}left\_\allowbreak{}to\_\allowbreak{}machine} & Move the box from the left conveyor to the machine platform. \\
4 & \texttt{move\_\allowbreak{}box\_\allowbreak{}left\_\allowbreak{}to\_\allowbreak{}right} & Move the box from the left conveyor to the right conveyor. \\
5 & \texttt{move\_\allowbreak{}box\_\allowbreak{}machine\_\allowbreak{}to\_\allowbreak{}left} & Move the box from the machine platform to the left conveyor. \\
6 & \texttt{move\_\allowbreak{}box\_\allowbreak{}machine\_\allowbreak{}to\_\allowbreak{}right} & Move the box from the machine platform to the right conveyor. \\
7 & \texttt{move\_\allowbreak{}box\_\allowbreak{}right\_\allowbreak{}to\_\allowbreak{}machine} & Move the box from the right conveyor to the machine platform. \\
\addlinespace[4pt]
\multicolumn{3}{@{}l@{}}{\textbf{Counter Wiping}}\\*
\multicolumn{3}{@{}l@{}}{\quad\texttt{suite03-easy-1}\enspace\textit{Counter Wiping 1}}\\*
8 & \texttt{wipe\_\allowbreak{}all\_\allowbreak{}red} & Wipe all red spots without touching any blue spot. \\
9 & \texttt{wipe\_\allowbreak{}around} & Wipe the black patch surrounding the central block. \\
10 & \texttt{wipe\_\allowbreak{}in\_\allowbreak{}order} & Wipe the red spot, then the blue spot, then the black spot. \\
11 & \texttt{wipe\_\allowbreak{}red\_\allowbreak{}spot} & Wipe the red spot on the slanted surface. \\
12 & \texttt{wipe\_\allowbreak{}upper\_\allowbreak{}half} & Wipe only the uphill half of the black surface. Do not touch the downhill half. \\
13 & \texttt{wipe\_\allowbreak{}whole\_\allowbreak{}surface} & Wipe the whole black square on the slanted surface. \\
\addlinespace[4pt]
\multicolumn{3}{@{}l@{}}{\textbf{Wall Drilling}}\\*
\multicolumn{3}{@{}l@{}}{\quad\texttt{suite04-easy-1}\enspace\textit{Wall Drilling 1}}\\*
14 & \texttt{drill\_\allowbreak{}blue\_\allowbreak{}ring} & Drill the hole with the blue ring. \\
15 & \texttt{drill\_\allowbreak{}center\_\allowbreak{}and\_\allowbreak{}below} & Drill the center hole and the hole directly below it. \\
16 & \texttt{drill\_\allowbreak{}four\_\allowbreak{}corners} & Drill holes of the four corners. \\
17 & \texttt{drill\_\allowbreak{}hole\_\allowbreak{}5\_\allowbreak{}and\_\allowbreak{}withdraw} & Drill hole 5 and withdraw. \\
18 & \texttt{drill\_\allowbreak{}left\_\allowbreak{}to\_\allowbreak{}right\_\allowbreak{}diagonal} & Drill holes forming the left-to-right top-to-bottom diagonal. \\
19 & \texttt{drill\_\allowbreak{}top\_\allowbreak{}row} & Drill holes on the top row. \\
\addlinespace[4pt]
\multicolumn{3}{@{}l@{}}{\textbf{Bar Counter}}\\*
\multicolumn{3}{@{}l@{}}{\quad\texttt{suite05-medium-1}\enspace\textit{Bar Counter 1}}\\*
20 & \texttt{move\_\allowbreak{}chairs\_\allowbreak{}outside\_\allowbreak{}circles} & Move all three chairs completely outside every circle. \\
21 & \texttt{pull\_\allowbreak{}black\_\allowbreak{}chair\_\allowbreak{}to\_\allowbreak{}black\_\allowbreak{}circle} & Pull the black chair from the maroon circle into the black circle. \\
22 & \texttt{pull\_\allowbreak{}chair\_\allowbreak{}to\_\allowbreak{}rightmost\_\allowbreak{}circle} & Pull the single chair into the rightmost circle. \\
23 & \texttt{pull\_\allowbreak{}chairs\_\allowbreak{}to\_\allowbreak{}matching\_\allowbreak{}circles} & Pull all three chairs into the circles matching their seat colors. \\
24 & \texttt{sort\_\allowbreak{}chairs\_\allowbreak{}by\_\allowbreak{}height} & Sort the chairs by height: shortest on the left, medium in the middle, and tallest on the right. \\
25 & \texttt{swap\_\allowbreak{}left\_\allowbreak{}and\_\allowbreak{}right\_\allowbreak{}chairs} & Swap the leftmost and rightmost chairs and keep the middle chair in place. \\
26 & \texttt{swap\_\allowbreak{}maroon\_\allowbreak{}and\_\allowbreak{}navy\_\allowbreak{}chairs} & Swap the maroon chair on the black circle with the navy chair on the navy circle. \\
\addlinespace[4pt]
\multicolumn{3}{@{}l@{}}{\textbf{Parallel Shelves}}\\*
\multicolumn{3}{@{}l@{}}{\quad\texttt{suite06-medium-1}\enspace\textit{Left Shelf Manipulation}}\\*
27 & \texttt{gather\_\allowbreak{}cans\_\allowbreak{}on\_\allowbreak{}left\_\allowbreak{}level\_\allowbreak{}2\_\allowbreak{}shelf} & Arrange the red, blue, and green cans from front to rear on left shelf level 2. \\
28 & \texttt{move\_\allowbreak{}blue\_\allowbreak{}can\_\allowbreak{}to\_\allowbreak{}left\_\allowbreak{}level\_\allowbreak{}3\_\allowbreak{}shelf} & Move the blue can from left shelf level 1 to left shelf level 3. \\
29 & \texttt{move\_\allowbreak{}green\_\allowbreak{}can\_\allowbreak{}to\_\allowbreak{}left\_\allowbreak{}level\_\allowbreak{}2\_\allowbreak{}shelf} & Move the green can from left shelf level 3 to left shelf level 2. \\
30 & \texttt{move\_\allowbreak{}red\_\allowbreak{}can\_\allowbreak{}to\_\allowbreak{}left\_\allowbreak{}level\_\allowbreak{}1\_\allowbreak{}shelf} & Move the red can from left shelf level 3 to left shelf level 1. \\
31 & \texttt{sort\_\allowbreak{}cans\_\allowbreak{}across\_\allowbreak{}left\_\allowbreak{}shelf\_\allowbreak{}levels} & Place red on left level 1, green on left level 2, and blue on left level 3. \\
\multicolumn{3}{@{}l@{}}{\quad\texttt{suite06-medium-2}\enspace\textit{Level 2 Shelf Transfers}}\\*
32 & \texttt{arrange\_\allowbreak{}cans\_\allowbreak{}on\_\allowbreak{}right\_\allowbreak{}level\_\allowbreak{}2\_\allowbreak{}shelf} & Arrange red, green, and blue from front to rear on right shelf level 2. \\
33 & \texttt{move\_\allowbreak{}blue\_\allowbreak{}can\_\allowbreak{}to\_\allowbreak{}left\_\allowbreak{}level\_\allowbreak{}2\_\allowbreak{}shelf} & Move the blue can from right shelf level 2 to left shelf level 2. \\
34 & \texttt{move\_\allowbreak{}red\_\allowbreak{}can\_\allowbreak{}to\_\allowbreak{}right\_\allowbreak{}level\_\allowbreak{}2\_\allowbreak{}shelf} & Move the red can from left shelf level 2 to right shelf level 2. \\
35 & \texttt{put\_\allowbreak{}green\_\allowbreak{}can\_\allowbreak{}between\_\allowbreak{}red\_\allowbreak{}and\_\allowbreak{}blue} & Put the green can into the middle slot between red and blue on left shelf level 2. \\
36 & \texttt{swap\_\allowbreak{}cans\_\allowbreak{}across\_\allowbreak{}level\_\allowbreak{}2\_\allowbreak{}shelves} & Exchange red and blue across the level 2 shelves while placing green in the left rear slot. \\
\multicolumn{3}{@{}l@{}}{\quad\texttt{suite06-hard-3}\enspace\textit{Full Shelf Coordination}}\\*
37 & \texttt{distribute\_\allowbreak{}cans\_\allowbreak{}across\_\allowbreak{}both\_\allowbreak{}racks} & Move red to right level 1, blue to left level 2, and green to right level 3. \\
38 & \texttt{exchange\_\allowbreak{}cans\_\allowbreak{}between\_\allowbreak{}alternating\_\allowbreak{}shelves} & Transfer each can to the opposite rack and rotate its shelf level: red to right 2, blue to left 3, green to right 1. \\
39 & \texttt{move\_\allowbreak{}all\_\allowbreak{}cans\_\allowbreak{}to\_\allowbreak{}red\_\allowbreak{}rack} & Move all three cans onto the left rack where the red can initially rests. \\
40 & \texttt{move\_\allowbreak{}blue\_\allowbreak{}can\_\allowbreak{}to\_\allowbreak{}right\_\allowbreak{}level\_\allowbreak{}1\_\allowbreak{}shelf} & Move blue to right level 1, green to right level 2, and red to right level 3. \\
41 & \texttt{reverse\_\allowbreak{}cans\_\allowbreak{}across\_\allowbreak{}rack\_\allowbreak{}levels} & Reverse the can heights while transferring all three from the right rack to the left rack. \\
42 & \texttt{sort\_\allowbreak{}cans\_\allowbreak{}on\_\allowbreak{}opposite\_\allowbreak{}rack} & Sort red, blue, and green onto right levels 1, 2, and 3 after collecting them from all left levels. \\
43 & \texttt{swap\_\allowbreak{}red\_\allowbreak{}and\_\allowbreak{}blue\_\allowbreak{}cans} & Swap the red and blue cans onto their matching marks across the racks; keep green on its mark. \\
\addlinespace[4pt]
\multicolumn{3}{@{}l@{}}{\textbf{Laboratory}}\\*
\multicolumn{3}{@{}l@{}}{\quad\texttt{suite07-easy-1}\enspace\textit{Incubator door operations}}\\*
44 & \texttt{close\_\allowbreak{}incubator} & Close the incubator door. \\
45 & \texttt{open\_\allowbreak{}incubator} & Open the incubator door to at least 60 degrees. \\
\multicolumn{3}{@{}l@{}}{\quad\texttt{suite07-medium-2}\enspace\textit{Open incubator labware transfers}}\\*
46 & \texttt{move\_\allowbreak{}glass\_\allowbreak{}s2\_\allowbreak{}to\_\allowbreak{}tray} & Move the beaker glass from incubator shelf 2 to tray interior. \\
47 & \texttt{move\_\allowbreak{}glass\_\allowbreak{}tray\_\allowbreak{}to\_\allowbreak{}s1} & Move the beaker glass from tray interior to incubator shelf 1. \\
48 & \texttt{move\_\allowbreak{}tube\_\allowbreak{}r2\_\allowbreak{}to\_\allowbreak{}r6} & Move the sample tube from rack hole 02 to rack hole 06. \\
49 & \texttt{move\_\allowbreak{}tube\_\allowbreak{}r2\_\allowbreak{}to\_\allowbreak{}s1} & Move the sample tube from rack hole 02 to incubator shelf 1. \\
50 & \texttt{move\_\allowbreak{}tube\_\allowbreak{}s1\_\allowbreak{}to\_\allowbreak{}r1} & Move the sample tube from incubator shelf 1 to rack hole 01. \\
51 & \texttt{move\_\allowbreak{}tube\_\allowbreak{}s2\_\allowbreak{}to\_\allowbreak{}r3} & Move the sample tube from incubator shelf 2 to rack hole 03. \\
\multicolumn{3}{@{}l@{}}{\quad\texttt{suite07-hard-3}\enspace\textit{Ordered laboratory workflows}}\\*
52 & \texttt{move\_\allowbreak{}tube\_\allowbreak{}r1\_\allowbreak{}via\_\allowbreak{}r5\_\allowbreak{}to\_\allowbreak{}r6} & Move the sample tube from rack slot 01 to slot 05, then to slot 06. \\
53 & \texttt{open\_\allowbreak{}incubator\_\allowbreak{}move\_\allowbreak{}glass\_\allowbreak{}to\_\allowbreak{}tray} & Open the incubator, then move the beaker from shelf 2 to the tray. \\
54 & \texttt{open\_\allowbreak{}load\_\allowbreak{}glass\_\allowbreak{}close\_\allowbreak{}incubator} & Open the incubator, move the beaker from the tray to shelf 1, then close the incubator. \\
55 & \texttt{open\_\allowbreak{}unload\_\allowbreak{}tube\_\allowbreak{}r4\_\allowbreak{}close\_\allowbreak{}incubator} & Open the incubator, move the sample tube from shelf 2 to rack slot 04, then close the incubator. \\
56 & \texttt{put\_\allowbreak{}tube\_\allowbreak{}r4\_\allowbreak{}in\_\allowbreak{}incubator\_\allowbreak{}close} & Move the sample tube from rack slot 04 to incubator shelf 1, then close the incubator. \\
\addlinespace[4pt]
\multicolumn{3}{@{}l@{}}{\textbf{Machine Tending}}\\*
\multicolumn{3}{@{}l@{}}{\quad\texttt{suite08-easy-1}\enspace\textit{Drawer operations and cycles}}\\*
57 & \texttt{close\_\allowbreak{}bottom\_\allowbreak{}drawer} & Close the bottom drawer. \\
58 & \texttt{close\_\allowbreak{}open\_\allowbreak{}middle\_\allowbreak{}drawer} & Close the middle drawer, then open it. \\
59 & \texttt{open\_\allowbreak{}bottom\_\allowbreak{}drawer} & Open the bottom drawer. \\
60 & \texttt{open\_\allowbreak{}close\_\allowbreak{}second\_\allowbreak{}from\_\allowbreak{}top\_\allowbreak{}drawer} & Open the second drawer from the top, then close it. \\
61 & \texttt{open\_\allowbreak{}top\_\allowbreak{}drawer} & Open the top drawer. \\
\multicolumn{3}{@{}l@{}}{\quad\texttt{suite08-medium-2}\enspace\textit{Open drawer battery handling}}\\*
62 & \texttt{move\_\allowbreak{}blue\_\allowbreak{}battery\_\allowbreak{}to\_\allowbreak{}middle\_\allowbreak{}rack} & Move the blue battery from the middle drawer to rack level 3. \\
63 & \texttt{move\_\allowbreak{}green\_\allowbreak{}battery\_\allowbreak{}to\_\allowbreak{}bottom\_\allowbreak{}drawer} & Move the green battery from the rack into the empty slot in the bottom drawer. \\
64 & \texttt{move\_\allowbreak{}red\_\allowbreak{}battery\_\allowbreak{}to\_\allowbreak{}bottom\_\allowbreak{}rack} & Move the red battery from the top drawer to the bottom rack level. \\
65 & \texttt{push\_\allowbreak{}red\_\allowbreak{}battery} & Push the red battery along rack level 3 into the red circle at the far rear side. \\
66 & \texttt{switch\_\allowbreak{}red\_\allowbreak{}green\_\allowbreak{}battery} & Swap the red battery in the second drawer with the green battery on rack level 2. \\
\multicolumn{3}{@{}l@{}}{\quad\texttt{suite08-hard-3}\enspace\textit{Ordered machine tending workflows}}\\*
67 & \texttt{load\_\allowbreak{}blue\_\allowbreak{}middle\_\allowbreak{}drawer\_\allowbreak{}close} & Put the blue battery into the open middle drawer, then close it. \\
68 & \texttt{open\_\allowbreak{}bottom\_\allowbreak{}drawer\_\allowbreak{}load\_\allowbreak{}black\_\allowbreak{}close} & Open the bottom drawer, put the black battery into its front left slot, then close the drawer. \\
69 & \texttt{open\_\allowbreak{}bottom\_\allowbreak{}drawer\_\allowbreak{}load\_\allowbreak{}green} & Open the bottom drawer, then put the green battery into its rear right slot. \\
70 & \texttt{open\_\allowbreak{}second\_\allowbreak{}drawer\_\allowbreak{}swap\_\allowbreak{}close} & Open the second drawer from the bottom, swap its red battery with the green battery on rack level 2, then close the drawer. \\
71 & \texttt{open\_\allowbreak{}top\_\allowbreak{}drawer\_\allowbreak{}unload\_\allowbreak{}red\_\allowbreak{}close} & Open the top drawer, move the red battery to rack level 1, then close the drawer. \\
\addlinespace[4pt]
\multicolumn{3}{@{}l@{}}{\textbf{Server Rack}}\\*
\multicolumn{3}{@{}l@{}}{\quad\texttt{suite09-easy-1}\enspace\textit{Rack doors}}\\*
72 & \texttt{close\_\allowbreak{}left\_\allowbreak{}rack} & Close the left rack door fully. \\
73 & \texttt{close\_\allowbreak{}right\_\allowbreak{}rack} & Close the right rack door fully. \\
74 & \texttt{open\_\allowbreak{}left\_\allowbreak{}rack} & Open the left rack door to at least 60 degrees. \\
75 & \texttt{open\_\allowbreak{}right\_\allowbreak{}rack} & Open the right rack door to at least 60 degrees. \\
\multicolumn{3}{@{}l@{}}{\quad\texttt{suite09-easy-2}\enspace\textit{Accessible rack controls}}\\*
76 & \texttt{operate\_\allowbreak{}all\_\allowbreak{}controls\_\allowbreak{}left} & Press the green and yellow buttons in the left rack and turn its red rocker switch ON. \\
77 & \texttt{press\_\allowbreak{}green\_\allowbreak{}right} & Press the green button in the right rack. \\
78 & \texttt{press\_\allowbreak{}yellow\_\allowbreak{}then\_\allowbreak{}green\_\allowbreak{}left} & Press the yellow button, then the green button in the left rack. \\
79 & \texttt{toggle\_\allowbreak{}red\_\allowbreak{}switch\_\allowbreak{}both} & Turn the red switches in both the left and right racks ON. \\
80 & \texttt{toggle\_\allowbreak{}red\_\allowbreak{}switch\_\allowbreak{}right} & Turn the red rocker switch in the right rack ON. \\
\multicolumn{3}{@{}l@{}}{\quad\texttt{suite09-hard-3}\enspace\textit{Rack access and control sequences}}\\*
81 & \texttt{open\_\allowbreak{}left\_\allowbreak{}controls\_\allowbreak{}close} & Open the left rack door, then press its green button and press its yellow button and turn its red rocker switch ON, then close its door fully. \\
82 & \texttt{open\_\allowbreak{}right\_\allowbreak{}switch\_\allowbreak{}close} & Open the right rack door, then turn its red rocker switch ON, then close its door fully. \\
83 & \texttt{open\_\allowbreak{}right\_\allowbreak{}yellow\_\allowbreak{}close} & Open the right rack door, then press its yellow button, then close its door fully. \\
84 & \texttt{press\_\allowbreak{}buttons\_\allowbreak{}right\_\allowbreak{}close} & Press the green and yellow buttons in the right rack, then close its door fully. \\
85 & \texttt{press\_\allowbreak{}green\_\allowbreak{}left\_\allowbreak{}close} & Open the left rack door, then press its green button, then close its door fully. \\
\addlinespace[4pt]
\multicolumn{3}{@{}l@{}}{\textbf{Two Chambers}}\\*
\multicolumn{3}{@{}l@{}}{\quad\texttt{suite10-easy-1}\enspace\textit{Button colors and sequences}}\\*
86 & \texttt{press\_\allowbreak{}black\_\allowbreak{}then\_\allowbreak{}black\_\allowbreak{}cable} & Press the black button, then the button connected to the black cable. \\
87 & \texttt{press\_\allowbreak{}buttons\_\allowbreak{}by\_\allowbreak{}cap\_\allowbreak{}sequence} & Press the blue button, then the red button, then the black button. \\
88 & \texttt{press\_\allowbreak{}middle\_\allowbreak{}button} & Press the button in the middle. \\
89 & \texttt{press\_\allowbreak{}red\_\allowbreak{}button} & Press the red button. \\
90 & \texttt{press\_\allowbreak{}red\_\allowbreak{}cable\_\allowbreak{}button} & Press the button connected to the red cable. \\
\multicolumn{3}{@{}l@{}}{\quad\texttt{suite10-medium-2}\enspace\textit{Button and slot door sequences}}\\*
91 & \texttt{close\_\allowbreak{}right\_\allowbreak{}slot\_\allowbreak{}door} & Press and release blue button, then close the right slot door. \\
92 & \texttt{open\_\allowbreak{}left\_\allowbreak{}slot\_\allowbreak{}door} & Press and release red button, then open the left slot door. \\
93 & \texttt{press\_\allowbreak{}black\_\allowbreak{}cycle\_\allowbreak{}left\_\allowbreak{}slot} & Press and release black button, then open the left slot door, then close the left slot door. \\
94 & \texttt{press\_\allowbreak{}buttons\_\allowbreak{}by\_\allowbreak{}cable\_\allowbreak{}sequence} & Press and release red cable button, then blue cable button, then black cable button, then close the left slot door, then close the right slot door. \\
95 & \texttt{press\_\allowbreak{}cap\_\allowbreak{}sequence\_\allowbreak{}open\_\allowbreak{}both} & Press and release blue button, then red button, then black button, then open the left slot door, then open the right slot door. \\
\multicolumn{3}{@{}l@{}}{\quad\texttt{suite10-hard-3}\enspace\textit{Button access and cassette loading}}\\*
96 & \texttt{load\_\allowbreak{}both\_\allowbreak{}cassette\_\allowbreak{}slots} & Press and release blue button, then black button, then open the left slot door, then seat and release cassette a in the left slot, then close the left slot door, then open the right slot door, then seat and release cassette b in the right slot, then close the right slot door. \\
97 & \texttt{place\_\allowbreak{}cassette\_\allowbreak{}blue\_\allowbreak{}up} & Press and release red button, then open the left slot door, then seat and release cassette in the left slot blue side up, then close the left slot door. \\
98 & \texttt{press\_\allowbreak{}blue\_\allowbreak{}load\_\allowbreak{}left\_\allowbreak{}slot} & Press and release blue button, then open the left slot door, then seat and release cassette in the left slot, then close the left slot door. \\
99 & \texttt{press\_\allowbreak{}cable\_\allowbreak{}load\_\allowbreak{}right\_\allowbreak{}blue\_\allowbreak{}up} & Press and release red cable button, then black cable button, then open the right slot door, then seat and release cassette in the right slot blue side up, then close the right slot door. \\
100 & \texttt{press\_\allowbreak{}red\_\allowbreak{}load\_\allowbreak{}right\_\allowbreak{}slot} & Press and release red button, then open the right slot door, then seat and release cassette in the right slot, then close the right slot door. \\
\end{longtable}

\endgroup


\end{document}